\documentclass[10pt]{article}
\usepackage[letterpaper,textwidth=5.5in,top=1in,bottom=1in,footskip=30pt]{geometry}
\usepackage[T1]{fontenc}

\usepackage[scaled=0.9]{helvet}

\usepackage{cite}
\usepackage{amsmath,amssymb,amsfonts}
\usepackage{graphicx}
\usepackage{textcomp}
\usepackage{xcolor}
\usepackage{tikz}
\usetikzlibrary{arrows.meta,positioning,calc}
\usepackage{booktabs}
\usepackage{array}
\usepackage{multirow}
\usepackage{url}
\usepackage{enumitem}
\usepackage{microtype}
\usepackage{placeins}
\usepackage{titlesec}
\usepackage[font=normalsize,labelfont=normalfont,labelsep=colon]{caption}
\titleformat{\section}{\normalfont\large\bfseries}{\thesection}{1em}{}
\titleformat{\subsection}{\normalfont\normalsize\bfseries}{\thesubsection}{1em}{}
\titleformat{\subsubsection}{\normalfont\normalsize\bfseries}{\thesubsubsection}{1em}{}
\titlespacing*{\section}{0pt}{14pt plus 3pt minus 2pt}{9pt plus 2pt minus 1pt}
\titlespacing*{\subsection}{0pt}{10pt plus 2pt minus 1pt}{5pt plus 1pt}
\renewcommand{\normalsize}{\fontsize{10}{10.95}\selectfont
  \abovedisplayskip 7pt plus 2pt minus 2pt
  \belowdisplayskip \abovedisplayskip
  \abovedisplayshortskip 2pt plus 2pt
  \belowdisplayshortskip 4pt plus 2pt minus 1pt}
\normalsize
\newcommand{\prTitleLine}[1]{\hbox to \textwidth{\hfil\raisebox{0pt}[0pt][0pt]{#1}\hfil}}
\newcommand{\prFrontMatter}[4]{%
  \thispagestyle{empty}%
  \begingroup
  \linespread{1}\selectfont
  \parskip=0pt
  \vbox{%
    \offinterlineskip
    \kern 7.2bp
    \hrule height 4pt
    \kern 29.98pt
    {\fontsize{17.28}{20}\selectfont\bfseries
      \prTitleLine{#1}%
      \kern 20pt
      \prTitleLine{#2}}%
    \kern 18.96pt
    \hrule height 1pt
    \kern 36pt
    \prTitleLine{%
      \kern-2.46bp\makebox[24bp][c]{\raisebox{-16.44bp}{\includegraphics[width=44pt]{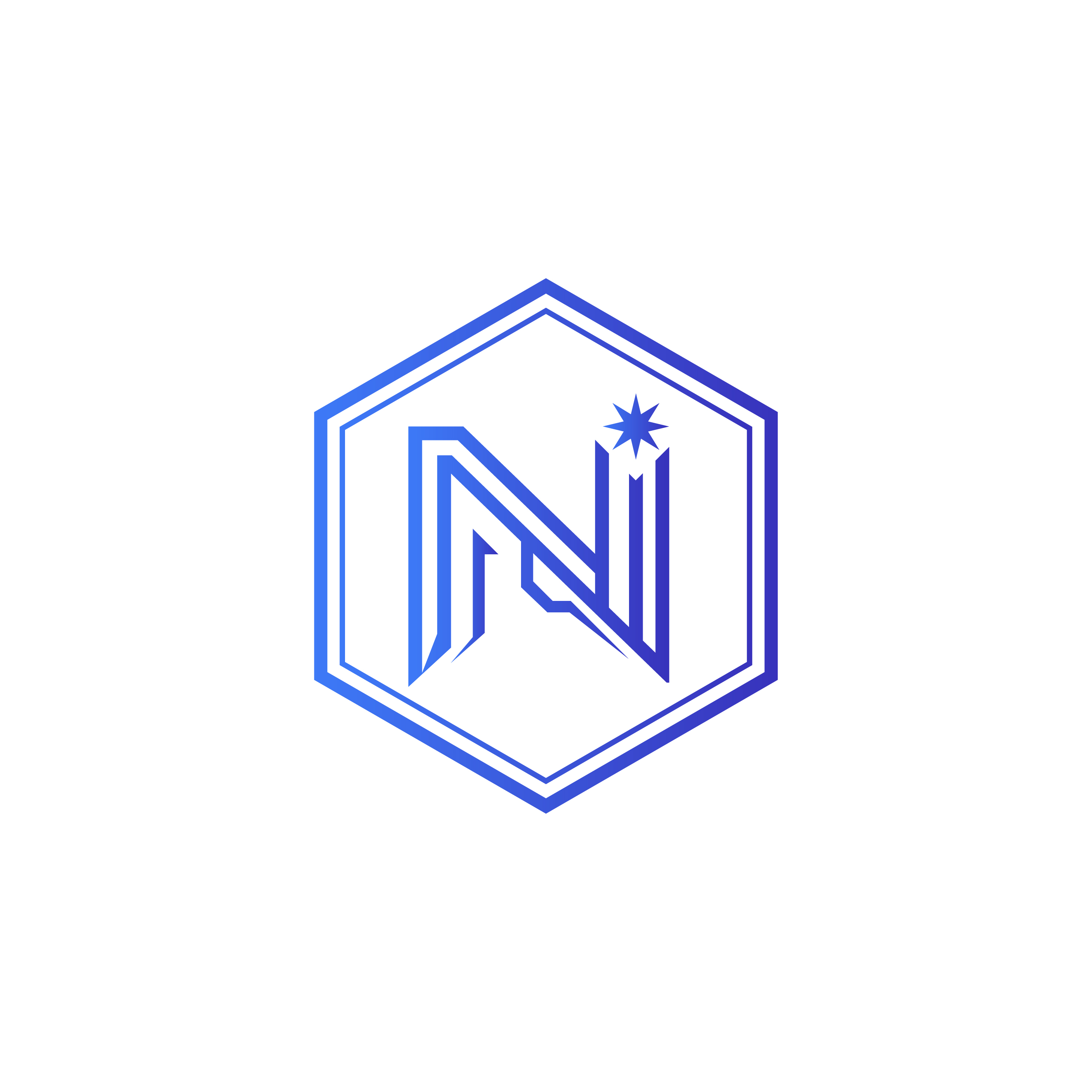}}}%
      \hspace{3.5bp}{\fontsize{12}{14}\selectfont\bfseries Nova-Silicon Team}}%
    \kern 15.95pt
    \prTitleLine{\normalfont\ttfamily\fontsize{9}{10}\selectfont xinxingyuan-sh@nova-silicon.com}%
    \kern 41.33pt
    \prTitleLine{\fontsize{12}{14}\selectfont\bfseries #3}%
  }%
  \nointerlineskip
  \prAbstractFont
  \vskip\dimexpr23.72pt-\ht\strutbox\relax
  \hbox to \textwidth{\hfil\vtop{%
    \hsize=\dimexpr\textwidth-72pt\relax
    \linewidth=\hsize
    \noindent\strut
    \input{#4}\par
  }\hfil}%
  \endgroup
}

\definecolor{razaviInk}{HTML}{111111}
\definecolor{n2sInk}{HTML}{1F2937}
\definecolor{n2sSupply}{HTML}{C92A2A}
\definecolor{n2sBias}{HTML}{B45309}
\definecolor{n2sSig}{HTML}{1D4ED8}
\definecolor{n2sMuted}{HTML}{4B5563}
\definecolor{n2sFrame}{HTML}{9CA3AF}
\definecolor{n2sFrameText}{HTML}{6B7280}
\definecolor{discBlue}{HTML}{0072B2}
\definecolor{discGreen}{HTML}{00876C}
\definecolor{discOrange}{HTML}{D97706}
\definecolor{discRed}{HTML}{C92A2A}
\definecolor{discInk}{HTML}{1F2937}
\definecolor{discGray}{HTML}{52606D}
\definecolor{discLight}{HTML}{E5E7EB}
\definecolor{discBgBlue}{HTML}{EFF6FF}
\definecolor{discBgGreen}{HTML}{ECFDF5}
\definecolor{discBgAmber}{HTML}{FFFBEB}

\newcommand{\nCdiscRt}{67}
\newcommand{\nCorpusN}{107}
\newcommand{\nFdiscN}{25}
\newcommand{\nFreshNontriv}{18}
\newcommand{\nGoldN}{20}
\newcommand{\nPllPages}{17}
\newcommand{\nPllTime}{11.1}
\newcommand{\nSarElems}{973}
\newcommand{\nSarPages}{41}
\newcommand{\nSarTime}{28.9}
\newcommand{\nSynPages}{15}

\newcommand{\nArbDsGuardBetterPct}{5.3}
\newcommand{\nArbSolGuardBetterPct}{11.5}
\newcommand{\nGateCells}{113}
\newcommand{\nArbAstraGuardBetter}{23}
\newcommand{\nArbAstraGuardBetterPct}{20.4}
\newcommand{\nArbAstraGuarddCross}{-51}
\newcommand{\nArbAstraN}{113}
\newcommand{\nArbAstraRawHardFail}{7}
\newcommand{\nArbAstraRawdCrossPlain}{17}
\newcommand{\nRevArbAstraGuardHard}{0.0 (0)}
\newcommand{\nRevArbAstraGuardHarm}{0.0 (0)}
\newcommand{\nRevArbAstraGuardImpr}{20.4 (23)}
\newcommand{\nRevArbAstraGuardLost}{0/9}
\newcommand{\nRevArbAstraGuarddBends}{$-$40}
\newcommand{\nRevArbAstraGuarddCross}{$-$51}
\newcommand{\nRevArbAstraGuarddSym}{+4}
\newcommand{\nRevArbAstraRawHard}{6.2 (7)}
\newcommand{\nRevArbAstraRawHarm}{23.0 (26)}
\newcommand{\nRevArbAstraRawImpr}{19.5 (22)}
\newcommand{\nRevArbAstraRawLost}{2/9}
\newcommand{\nRevArbAstraRawdBends}{+0}
\newcommand{\nRevArbAstraRawdCross}{+17}
\newcommand{\nRevArbAstraRawdSym}{+3}
\newcommand{\nRevArbAstraSigHard}{0.0 (0)}
\newcommand{\nRevArbAstraSigHarm}{19.5 (22)}
\newcommand{\nRevArbAstraSigImpr}{20.4 (23)}
\newcommand{\nRevArbAstraSigLost}{1/9}
\newcommand{\nRevArbAstraSigdBends}{+38}
\newcommand{\nRevArbAstraSigdCross}{+65}
\newcommand{\nRevArbAstraSigdSym}{+0}
\newcommand{\nRevArbDsGuardHard}{0.0 (0)}
\newcommand{\nRevArbDsGuardHarm}{0.0 (0)}
\newcommand{\nRevArbDsGuardImpr}{5.3 (18)}
\newcommand{\nRevArbDsGuardLost}{0/27}
\newcommand{\nRevArbDsGuarddBends}{$-$49}
\newcommand{\nRevArbDsGuarddCross}{$-$87}
\newcommand{\nRevArbDsGuarddSym}{+1}
\newcommand{\nRevArbDsRawHard}{0.6 (2)}
\newcommand{\nRevArbDsRawHarm}{15.6 (53)}
\newcommand{\nRevArbDsRawImpr}{5.3 (18)}
\newcommand{\nRevArbDsRawLost}{2/27}
\newcommand{\nRevArbDsRawdBends}{+23}
\newcommand{\nRevArbDsRawdCross}{+232}
\newcommand{\nRevArbDsRawdSym}{+0}
\newcommand{\nRevArbDsSigHard}{0.0 (0)}
\newcommand{\nRevArbDsSigHarm}{13.9 (47)}
\newcommand{\nRevArbDsSigImpr}{5.3 (18)}
\newcommand{\nRevArbDsSigLost}{2/27}
\newcommand{\nRevArbDsSigdBends}{+11}
\newcommand{\nRevArbDsSigdCross}{+226}
\newcommand{\nRevArbDsSigdSym}{$-$1}
\newcommand{\nRevArbSolGuardHard}{0.0 (0)}
\newcommand{\nRevArbSolGuardHarm}{0.0 (0)}
\newcommand{\nRevArbSolGuardImpr}{11.5 (13)}
\newcommand{\nRevArbSolGuardLost}{0/9}
\newcommand{\nRevArbSolGuarddBends}{$-$21}
\newcommand{\nRevArbSolGuarddCross}{$-$37}
\newcommand{\nRevArbSolGuarddSym}{+3}
\newcommand{\nRevArbSolRawHard}{4.4 (5)}
\newcommand{\nRevArbSolRawHarm}{23.9 (27)}
\newcommand{\nRevArbSolRawImpr}{12.4 (14)}
\newcommand{\nRevArbSolRawLost}{2/9}
\newcommand{\nRevArbSolRawdBends}{+65}
\newcommand{\nRevArbSolRawdCross}{+1,128}
\newcommand{\nRevArbSolRawdSym}{+3}
\newcommand{\nRevArbSolSigHard}{0.0 (0)}
\newcommand{\nRevArbSolSigHarm}{22.1 (25)}
\newcommand{\nRevArbSolSigImpr}{11.5 (13)}
\newcommand{\nRevArbSolSigLost}{1/9}
\newcommand{\nRevArbSolSigdBends}{+17}
\newcommand{\nRevArbSolSigdCross}{+13}
\newcommand{\nRevArbSolSigdSym}{+1}
\newcommand{\nRevFlatCellsTotal}{152}
\newcommand{\nRevFlatElemsTotal}{1,742}
\newcommand{\nRevHierPagesTotal}{73}

\newcommand{\nCdiscCrossMed}{1}
\newcommand{\nCelklayeredCrossMed}{5}
\newcommand{\nCpBend}{4.9\times10^{-18}}
\newcommand{\nCpCross}{2.0\times10^{-14}}
\newcommand{\nCweaveCrossMed}{6}
\newcommand{\nFdiscCrossMed}{2}
\newcommand{\nFelklayeredCrossMed}{20}
\newcommand{\nFpBend}{1.9\times10^{-5}}
\newcommand{\nFpCross}{3.2\times10^{-4}}
\newcommand{\nFweaveCrossMed}{22}

\newcommand{\nPrArbAstraBendTieImpr}{6}
\newcommand{\nPrArbAstraRawDegradeOnly}{19}
\newcommand{\nPrArbAstraRawHarm}{26}
\newcommand{\nPrArbAstraRawImprTot}{22}
\newcommand{\nPrArbAstraRawNeutral}{65}
\newcommand{\nPrArbAstraRescuedRaw}{2}
\newcommand{\nPrArbAstraRetainedRaw}{21}
\newcommand{\nPrArbAstraStrictImpr}{17}
\newcommand{\nPrArbAstraTieOnlyHard}{0.0 (0)}
\newcommand{\nPrArbAstraTieOnlyHarm}{7.1 (8)}
\newcommand{\nPrArbAstraTieOnlyImpr}{1}
\newcommand{\nPrArbAstraTieOnlyImprPct}{0.9}
\newcommand{\nPrArbAstraTieOnlyLost}{1/9}
\newcommand{\nPrArbAstraTieOnlydBends}{+16}
\newcommand{\nPrArbAstraTieOnlydCross}{+119}
\newcommand{\nPrArbAstraTieOnlydSym}{$-$1}
\newcommand{\nPrArbAstraTokMedK}{297k}
\newcommand{\nPrArbAstraVsSolP}{0.006}
\newcommand{\nPrArbSolTieOnlyHarm}{7.1 (8)}
\newcommand{\nPrArbSolTieOnlyImpr}{0}
\newcommand{\nPrArbSolTieOnlyImprPct}{0.0}
\newcommand{\nPrArbSolTieOnlyLost}{1/9}
\newcommand{\nPrArbSolTieOnlydBends}{+20}
\newcommand{\nPrArbSolTieOnlydCross}{+34}
\newcommand{\nPrArbSolTieOnlydSym}{$-$1}
\newcommand{\nPrExplicitWeaveGuardBend}{630}
\newcommand{\nPrExplicitWeaveGuardCross}{193}
\newcommand{\nPrExplicitWeaveN}{85}
\newcommand{\nPrExplicitWeaveOtherBend}{2,839}
\newcommand{\nPrExplicitWeaveOtherCross}{1,002}
\newcommand{\nPrFreshCrossSaved}{35}
\newcommand{\nPrFreshCrossSavedTotal}{51}
\newcommand{\nPrFreshLargeNonGptPass}{0/40}
\newcommand{\nPrOaAllOk}{134}
\newcommand{\nPrOaNetproofOk}{107}
\newcommand{\nPrScaleBFourGpt}{66.7}
\newcommand{\nPrScaleBFourGptRound}{67}
\newcommand{\nPrScaleBFourN}{31}
\newcommand{\nPrScaleBFourNonGpt}{1.9}
\newcommand{\nPrScaleBFourNonGptRound}{2}
\newcommand{\nPrScaleBFourThinkRuns}{124}
\newcommand{\nPrScaleBFourThinkToK}{115}
\newcommand{\nPrScaleBOneGpt}{97.5}
\newcommand{\nPrScaleBOneGptRound}{98}
\newcommand{\nPrScaleBOneNonGpt}{62.5}
\newcommand{\nPrScaleBOneNonGptRound}{62}
\newcommand{\nPrScaleBThreeGpt}{81.0}
\newcommand{\nPrScaleBThreeGptRound}{81}
\newcommand{\nPrScaleBThreeNonGpt}{10.0}
\newcommand{\nPrScaleBThreeNonGptRound}{10}
\newcommand{\nPrScaleBTwoGpt}{89.9}
\newcommand{\nPrScaleBTwoGptRound}{90}
\newcommand{\nPrScaleBTwoNonGpt}{37.4}
\newcommand{\nPrScaleBTwoNonGptRound}{37}

\let\oldsection\section
\renewcommand{\section}{\FloatBarrier\oldsection}

\usepackage[hidelinks]{hyperref}

\hypersetup{pdftitle={From Netlist to Schematic: A CDK with AI Reasoning and AI-Native Tools},pdfauthor={Nova-Silicon Team},pdflang=en-US}
\newcommand{\prAbstractFont}{\fontsize{10}{10.95}\selectfont}
\begin{document}
\prFrontMatter{From Netlist to Schematic: A CDK with}%
  {AI Reasoning and AI-Native Tools}{Abstract}{sections/00_abstract_pr}
\vspace{12pt}
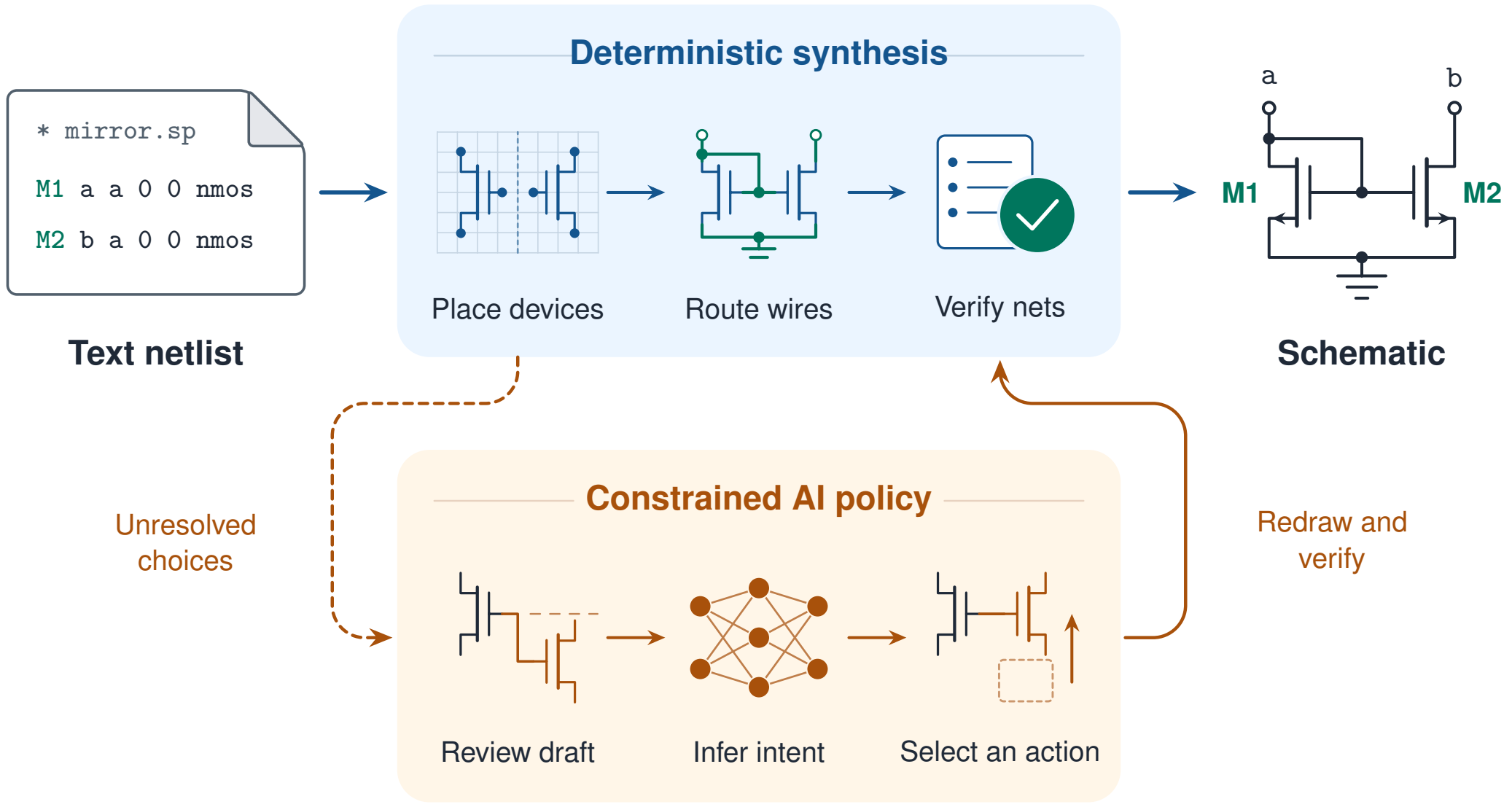
\begin{figure}[!h]
\centering
\resizebox{\textwidth}{!}{\begin{tikzpicture}[x=1mm,y=1mm,line cap=round,line join=round,
  every node/.style={inner sep=0pt,font=\sffamily},
  title/.style={font=\sffamily\bfseries\fontsize{11.5}{13}\selectfont,text=#1},
  smalltext/.style={font=\sffamily\fontsize{9.6}{11}\selectfont,text=#1},
  mono/.style={font=\ttfamily\fontsize{8.5}{10}\selectfont,text=discInk,anchor=west},
  pathline/.style={draw=inkblue,line width=1.25pt,-{Stealth[length=2.55mm,width=2.1mm]}},
  flowstep/.style={draw=#1,line width=.9pt,-{Stealth[length=1.9mm,width=1.6mm]}},
  consult/.style={draw=amber,line width=1pt,-{Stealth[length=2.5mm,width=2mm]},rounded corners=3.5mm}]
\definecolor{inkblue}{HTML}{14558E}
\definecolor{pale}{HTML}{EBF5FF}
\definecolor{amber}{HTML}{A8510B}
\definecolor{jade}{HTML}{00765D}
\definecolor{sand}{HTML}{FFF6E8}
\path[use as bounding box] (0,0) rectangle (166,89);
\begin{scope}[shift={(18,67.25)}]
\path[draw=discGray,fill=white,line width=.8pt,rounded corners=1mm]
 (-16,-11) -- (-16,11) -- (10,11) -- (16,5) -- (16,-11) -- cycle;
\path[draw=discGray,fill=discLight,line width=.8pt,rounded corners=.5mm] (10,11)--(10,5)--(16,5)--cycle;
\node[mono,text=discGray] at (-13,6.4) {* mirror.sp};
\node[mono] at (-13,0.4) {\textcolor{jade}{\textbf{M1}} a a 0 0 nmos};
\node[mono] at (-13,-5.1) {\textcolor{jade}{\textbf{M2}} b a 0 0 nmos};
\end{scope}
\node[title=discInk] at (18,50) {Text netlist};

\draw[pathline] (35.8,67.25)--(43,67.25);
\draw[pathline] (123,67.25)--(130.2,67.25);
\fill[pale,rounded corners=3.5mm] (44,49.5) rectangle (122,87.5);
\fill[sand,rounded corners=3.5mm] (44,1.5) rectangle (122,39.5);
\foreach \y/\tone in {82/inkblue,34/amber}{
 \draw[\tone!26,line width=.55pt] (48,\y)--(63,\y) (103,\y)--(118,\y);
}
\node[title=inkblue] at (83,82) {Deterministic synthesis};
\node[title=amber] at (83,34) {Constrained AI policy};
\def\heroFet#1{%
 \draw[#1,line width=.95pt] (0,-2.65)--(0,2.65);
 \draw[#1,line width=.72pt] (1.65,4.05)--(1.65,2.05)--(0,2.05)
 (0,-2.05)--(1.65,-2.05)--(1.65,-4.05)
 (-1.15,-2.1)--(-1.15,2.1) (-1.15,0)--(-2.45,0);
}
\begin{scope}[shift={(57,67.25)},scale=1.085]
 \draw[inkblue!24,line width=.37pt,step=2] (-8,-6) grid (8,6);
 \draw[inkblue!65,dash pattern=on 1.2pt off 1.4pt,line width=.6pt] (0,-6)--(0,6);
 \foreach \s in {-1,1}{
   \begin{scope}[xscale=\s]
    \begin{scope}[shift={(4,0)}]\heroFet{inkblue}\end{scope}
    \foreach \x/\y in {5.65/4.05,5.65/-4.05,1.55/0}{\fill[inkblue] (\x,\y) circle(.48);}
   \end{scope}
 }
\end{scope}
\begin{scope}[shift={(83,67.25)},scale=1.085]
 \foreach \s in {-1,1}{
   \begin{scope}[xscale=\s]
    \begin{scope}[shift={(4,0)}]\heroFet{inkblue}\end{scope}
    \draw[jade,line width=.94pt] (5.65,5.7)--(5.65,3.1) (1.6,0)--(0,0)
       (5.65,-3.2)--(5.65,-4.45)--(0,-4.45);
    \filldraw[fill=white,draw=jade,line width=.65pt] (5.65,5.7) circle(.5);
   \end{scope}
 }
 \draw[jade,line width=.94pt] (-5.65,3.8)--(0,3.8)--(0,0) (0,-4.45)--(0,-5.6)
    (-1.6,-5.6)--(1.6,-5.6) (-.85,-6.45)--(.85,-6.45);
 \foreach \x/\y in {-5.65/3.8,0/0,0/-4.45}{\fill[jade] (\x,\y) circle(.57);}
\end{scope}
\begin{scope}[shift={(109,67.25)},scale=1.085]
 \draw[inkblue,line width=.7pt,fill=white,rounded corners=.8mm] (-6.2,-5.55) rectangle (3.2,5.65);
 \foreach \y in {3,0.5,-2}{
   \draw[inkblue,line width=.65pt] (-3.2,\y)--(1.1,\y);
   \fill[inkblue] (-4.7,\y) circle(.47);
 }
 \filldraw[fill=jade,draw=pale,line width=1pt] (3.7,-2.25) circle(3.85);
 \draw[white,line width=1.2pt] (1.8,-2.25)--(3.2,-3.6)--(5.65,-.85);
\end{scope}
\foreach \x in {66.7,92.7}{\draw[flowstep=inkblue] (\x,67.25)--++(6.2,0);}
\node[smalltext=discInk] at (57,54.7) {Place devices};
\node[smalltext=discInk] at (83,54.7) {Route wires};
\node[smalltext=discInk] at (109,54.7) {Verify nets};
\draw[consult,dash pattern=on 2.6pt off 2.1pt] (57,49.5)--(57,44.5)--(37,44.5)--(37,19.25)--(43.5,19.25);
\draw[consult] (122.5,19.25)--(129,19.25)--(129,44.5)--(109,44.5)--(109,49.2);
\node[smalltext=amber,align=center] at (21.2,29.5) {Unresolved\\choices};
\node[smalltext=amber,align=center] at (144.8,29.5) {Redraw and\\verify};
\begin{scope}[shift={(57,19.25)},scale=1.09]
 \begin{scope}[shift={(-4,2.35)},xscale=-1]\heroFet{discInk}\end{scope}
 \begin{scope}[shift={(4,-2.35)}]\heroFet{amber}\end{scope}
 \draw[amber,line width=.8pt] (-1.55,2.35)--(0,2.35)--(0,-2.35)--(1.55,-2.35);
 \draw[amber!70,line width=.55pt,dashed] (1.25,2.35)--(7.9,2.35);
\end{scope}
\begin{scope}[shift={(83,19.25)},scale=1.09]
 \foreach \a in {-3.1,3.1}{\foreach \b in {-4.9,0,4.9}{
  \draw[amber!74,line width=.6pt] (-5.8,\a)--(0,\b)--(5.8,\a);}}
 \foreach \x/\y in {-5.8/3.1,-5.8/-3.1,0/4.9,0/0,0/-4.9,5.8/3.1,5.8/-3.1}{
  \filldraw[fill=amber,draw=sand,line width=.45pt] (\x,\y) circle(1.08);}
\end{scope}
\begin{scope}[shift={(109,19.25)},scale=1.09]
 \begin{scope}[shift={(-4.5,2.35)},xscale=-1]\heroFet{discInk}\end{scope}
 \draw[amber!60,line width=.65pt,dash pattern=on 1.5pt off 1.3pt,rounded corners=.5mm]
    (-.1,-6.3) rectangle (5.2,-2.2);
 \begin{scope}[shift={(2.85,2.35)}]\heroFet{amber}\end{scope}
 \draw[amber,line width=.85pt] (-2.05,2.35)--(.4,2.35);
 \draw[flowstep=amber] (7.1,-4.4)--(7.1,2.35);
\end{scope}
\foreach \x in {66.7,92.7}{\draw[flowstep=amber] (\x,19.25)--++(6.2,0);}
\node[smalltext=discInk] at (57,7) {Review draft};
\node[smalltext=discInk] at (83,7) {Infer intent};
\node[smalltext=discInk] at (109,7) {Select an action};
\begin{scope}[shift={(148,67.25)},draw=discInk,line width=.9pt]
\foreach \k in {-1,1}{
 \begin{scope}[xscale=\k]
 \draw (10,8.5)--(10,2.8)--(7,2.8) (7,-2.8)--(10,-2.8)--(10,-7)--(0,-7);
 \draw[line width=1.2pt] (7,-3.6)--(7,3.6);
 \draw (5.6,-2.8)--(5.6,2.8) (5.6,0)--(0,0);
 \draw[-{Stealth[length=1.45mm,width=1.3mm]}] (7,-2.8)--(9.7,-2.8);
 \draw[fill=white] (10,9.1) circle(.62);
 \end{scope}
}
\draw (-10,5.8)--(0,5.8)--(0,0) (0,-7)--(0,-9) (-2.6,-9)--(2.6,-9) (-1.6,-10.2)--(1.6,-10.2) (-.65,-11.4)--(.65,-11.4);
\foreach \x/\y in {-10/5.8,0/0,0/-7}{\fill[discInk] (\x,\y) circle(.65);}
\node[smalltext=discInk] at (-10,12.4) {\texttt{a}};
\node[smalltext=discInk] at (10,12.4) {\texttt{b}};
\node[smalltext=jade] at (-13,0) {\textbf{M1}};
\node[smalltext=jade] at (13,0) {\textbf{M2}};
\end{scope}
\node[title=discInk] at (148,50) {Schematic};
\end{tikzpicture}\unskip}
\caption{The deterministic engine can draw and verify a schematic on its own. For ambiguous choices, an optional AI policy selects an action that the engine executes and verifies.}
\label{fig:hero}
\end{figure}

\clearpage
\section{Introduction}
\label{sec:introduction}

Engineers review analog circuits through schematics. They trace current paths from the supply down to ground, check that matched devices such as differential pairs and current mirrors face each other, and follow signals from input to output~\cite{razavi}. The file that tools exchange, however, is usually a \emph{netlist}: a text list of devices and the nets their terminals connect to, with no positions and no picture (Fig.~\ref{fig:hero}, left). Engineers need to turn netlists back into schematics when they review circuits generated by AI~\cite{analogcoder}, debug netlist-driven layout flows~\cite{magical,align,bag2,glayout,layoutcopilot,panda,grain}, including agentic analog layout and chip floorplanning~\cite{analoglayoutworld,floorplanagents}, migrate legacy IP, or inspect post-layout extractions. Doing this by hand is slow, and existing tools either tile symbols joined by name tags or apply generic graph layout that ignores analog drawing conventions (Table~\ref{tab:related}).

\subsection*{Why constrain the model's decisions?}
Recent systems such as Schemato~\cite{schemato} and EEschematic~\cite{eeschematic} let a language model write a schematic directly. We tested eight models on \nRevFlatCellsTotal{} circuits with a 180\,s budget per circuit. GPT-6.2-Sol passed verification on 89.5\% of the circuits and drew 69.7\% of current mirrors symmetrically. On circuits with at least 15 elements, four reasoning models timed out in \nPrScaleBFourThinkToK{} of \nPrScaleBFourThinkRuns{} runs. A model may recognize a differential pair yet place its terminals where the wires cannot be routed cleanly.

\subsection*{A circuit design kit for constrained decisions}
\textbf{GUARD} (\textbf{G}ated \textbf{U}ncertainty \textbf{A}rbitration and \textbf{R}ound-trip \textbf{D}esign-intent schematic synthesis) packages analog design knowledge as a circuit design kit (CDK)~\cite{cdk}. Its AI-native tools expose the choices that require circuit reasoning and provide a way to evaluate each choice mechanically. For example, a model can infer which port carries the output of a capacitor array. The engine then determines where the capacitors, drivers, and wires should go.

This division of work lets us study two questions separately. How much does deterministic routing help when a model places devices? Once the engine can produce a verified drawing on its own, what can an AI policy still improve? Table~\ref{tab:related} compares the capabilities of representative approaches.

\begin{table}[!htbp]
\caption{Comparison of Netlist-to-Schematic Synthesis Approaches}
\label{tab:related}
\centering
\footnotesize
\setlength{\tabcolsep}{3.5pt}
\renewcommand{\arraystretch}{1.15}
\begin{tabular*}{\textwidth}{@{\extracolsep{\fill}}lcccccc@{}}
\toprule
\textbf{Method} & \textbf{Analog} & \textbf{Hierarchy} & \textbf{Geometry} & \textbf{Netlist} & \textbf{Acceptance} & \textbf{Virtuoso OA} \\
 & \textbf{idioms} & \textbf{\& arrays} & \textbf{synthesized by} & \textbf{verification} & \textbf{gate} & \textbf{output} \\
\midrule
EDA \texttt{SpiceIn} & $\times$ & hier.\ only & grid + stubs & by label & -- & $\checkmark$ \\
Hsu \& Lin~\cite{hsu2022} & blocks & $\times$ & RL policy & n/r & -- & n/r \\
Schemato~\cite{schemato} & fine-tuned & $\times$ & LLM & n/r & $\times$ & $\times$ \\
EEschematic~\cite{eeschematic} & prompt & $\times$ & LLM agent & n/r & $\times$ & $\times$ \\
Weave~\cite{weave} & $\times$ & $\times$ & layered graph & round-trip & -- & $\times$ \\
\textbf{GUARD (ours)} & \textbf{57 idioms} & \textbf{both} & \textbf{deterministic rules} & \textbf{per-bit \texttt{R\_CONN}} & \textbf{four-stage} & \textbf{$\checkmark$} \\
\bottomrule
\end{tabular*}\par\vspace{2.5pt}
\begin{minipage}{\textwidth}\scriptsize n/r denotes an unreported capability. A dash indicates that the method accepts no external decisions.\end{minipage}
\end{table}

\subsection*{Main findings}
\begin{itemize}[leftmargin=1.4em,itemsep=2pt,topsep=2pt]
\item \textbf{Deterministic synthesis.} GUARD verifies all \nRevFlatCellsTotal{} circuits and aligns 93.6\% of current mirrors. Median crossings on Corpus-107 and Fresh-25 are \nCdiscCrossMed{} and \nFdiscCrossMed{}, compared with \nCelklayeredCrossMed--\nCweaveCrossMed{} and \nFelklayeredCrossMed--\nFweaveCrossMed{} for ELK and Weave.
\item \textbf{AI placement with deterministic routing.} Verification rates rise from 74.3\% to 93.4\% for GPT-6.3-Astra and from 2.0\% to 91.4\% for GLM-5.3. GPT-6.2-Sol's median time falls from 33.0\,s to 10.9\,s.
\item \textbf{Constrained AI policy.} The acceptance gate prevents \nPrArbAstraRawHarm{} regressions from GPT-6.3-Astra's raw decisions and yields \nArbAstraGuardBetter{} improved drawings under the criteria in Section~\ref{sec:admission}.
\item \textbf{Hierarchical designs.} GUARD draws a \nPllPages-page PLL in \nPllTime\,s and a \nSarPages-page, \nSarElems-element SAR ADC in \nSarTime\,s.
\end{itemize}

\section{How GUARD Works}
\label{sec:overview}

\subsection{Problem formulation}
A hierarchical netlist $G$ specifies device models, parameters, ports, and terminal connections for each cell. A schematic $S$ adds positions and orientations, wires, junctions, labels, and references to child cells. Many drawings can represent the same netlist. A useful drawing must preserve every terminal connection while making signal paths and matched devices easy to follow.

\begin{figure}[!htbp]
\centering
\resizebox{\linewidth}{!}{%
\begin{tikzpicture}[x=1mm,y=1mm,line cap=round,line join=round,
 every node/.style={font=\sffamily\fontsize{7.4}{8.5}\selectfont,text=discInk,inner sep=0pt},
 head/.style={font=\sffamily\bfseries\fontsize{8.6}{10}\selectfont,text=#1},
 note/.style={font=\sffamily\fontsize{6.9}{8}\selectfont,text=discGray},
 arrow/.style={draw=#1,line width=.85pt,-{Stealth[length=2mm,width=1.55mm]}},
 box/.style={rounded corners=1.3mm,draw=#1!38,fill=#1!5,line width=.5pt}]
\path[box=discBlue] (0,22) rectangle (43,60);
\path[box=discOrange] (49,22) rectangle (98,60);
\path[box=discBlue] (104,22) rectangle (147,60);
\node[head=discBlue!85!black] at (21.5,55.5) {Verified draft $S_0$};
\node[head=discOrange!80!black] at (73.5,55.5) {Constrained AI policy};
\node[head=discBlue!85!black] at (125.5,55.5) {Candidate $S'$};
\def\bitcell#1#2#3{%
 \begin{scope}[shift={(#1,#2)}]
 \draw[discBlue,line width=.7pt] (0,0)--(0,#3);
 \draw[discInk,line width=.8pt] (-2.45,0)--(2.45,0) (-2.45,-1.25)--(2.45,-1.25);
 \draw[discBlue,line width=.7pt] (0,-1.25)--(0,-3.55) (0,-10)--(0,-12);
 \draw[discInk,fill=white,line width=.65pt] (0,-4.95)--(-2.8,-10)--(2.8,-10)--cycle;
 \draw[discInk,fill=white,line width=.6pt] (0,-4.25) circle (.7);
 \end{scope}}
\draw[discBlue,line width=.7pt] (8,47)--(36,47);
\fill[discBlue] (19,47) circle (.68);
\bitcell{8}{44}{3}\bitcell{19}{40}{7}\bitcell{30}{43}{4}
\fill[discBlue] (30,47) circle (.68);
\draw[discOrange,line width=.8pt,fill=white] (36,47)--(37.3,48.5)--(40,48.5)--(41.3,47)--(40,45.5)--(37.3,45.5)--cycle;
\node[note] at (21.5,25.2) {Bidirectional port};
\node at (73.5,48) {Which role does \texttt{top} play?};
\foreach \y/\name in {42/Input,30/Bidirectional}{
 \draw[discGray!60,fill=white] (57,\y) circle (1.2);
 \node[anchor=west,text=discGray] at (61,\y) {\name};}
\path[rounded corners=1mm,fill=discOrange!16] (54,33.3) rectangle (93,38.7);
\draw[discOrange,fill=white] (57,36) circle (1.25);
\fill[discOrange] (57,36) circle (.75);
\node[anchor=west,head=discOrange!80!black] at (61,36) {Output};
\node[note] at (73.5,25.2) {One structural decision $a$};
\draw[discBlue,line width=.7pt] (112,47)--(140,47);
\foreach \x in {123,134} \fill[discBlue] (\x,47) circle (.68);
\foreach \x in {112,123,134} \bitcell{\x}{43}{4}
\draw[discOrange,line width=.8pt,fill=white] (140,48.5)--(143,48.5)--(144.7,47)--(143,45.5)--(140,45.5)--cycle;
\node[note] at (125.5,25.2) {Engine redraws the array};
\draw[arrow=discOrange] (43,41)--(49,41);
\draw[arrow=discBlue] (98,41)--(104,41);
\path[box=discGreen] (49,0) rectangle (98,16);
\node[head=discGreen!80!black] at (73.5,11.3) {Four-stage acceptance gate};
\node[note] at (73.5,5.1) {Verify $S'$ and compare with $S_0$};
\draw[arrow=discBlue,rounded corners=1.2mm] (125.5,22)--(125.5,18.8)--(73.5,18.8)--(73.5,16);
\draw[arrow=discGray] (49,8)--(36,8);
\node[head=discGray] at (17,10.7) {Retain draft $S_0$};
\node[note] at (17,5.6) {If a check fails};
\draw[arrow=discGreen] (98,8)--(111,8);
\node[head=discGreen!80!black] at (130,10.7) {Accept $S'$};
\node[note] at (130,5.6) {If all checks pass};
\end{tikzpicture}}
\caption{The policy selects a port role for a capacitor DAC. The engine redraws and verifies the array. Figure~\ref{fig:case-study} shows the actual schematics.}
\label{fig:framework}
\end{figure}
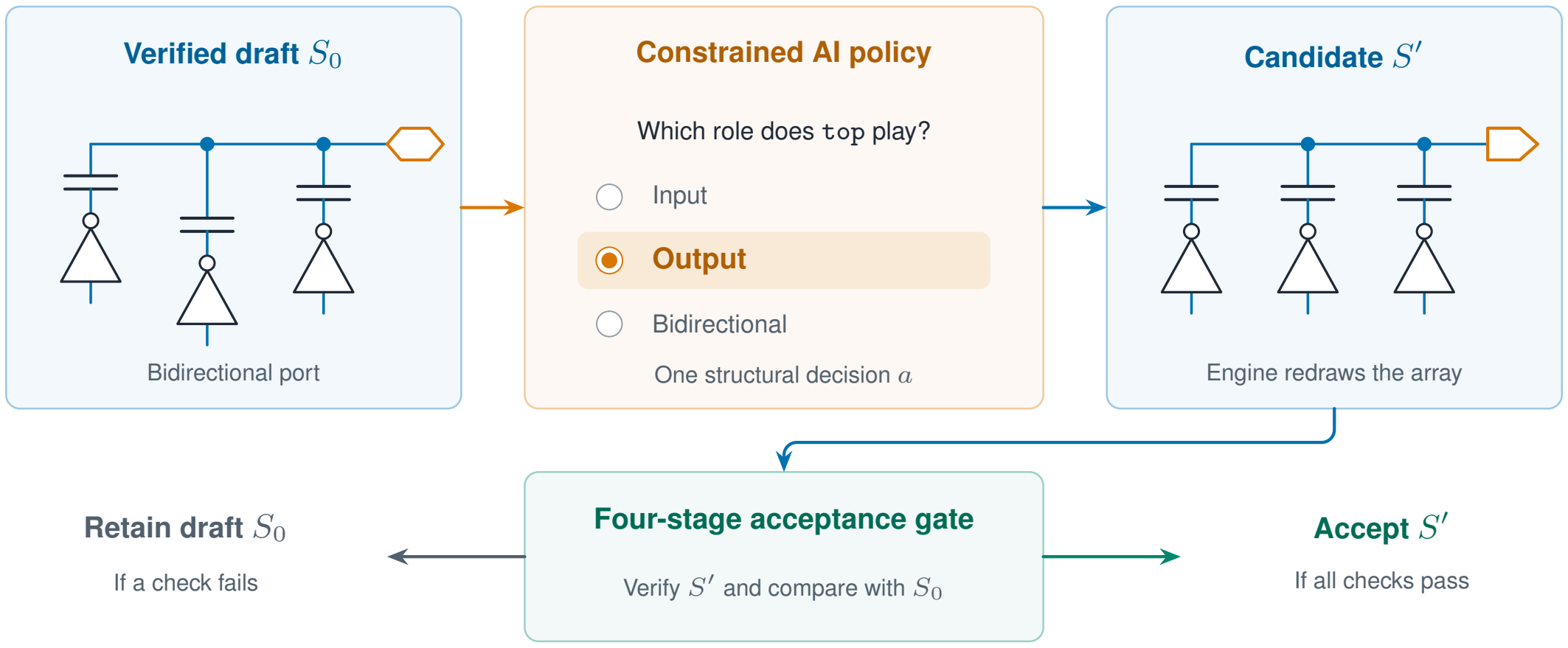

GUARD first constructs a verified draft $S_0$. If the topology leaves a choice open, the system can invoke an AI policy to resolve it (Fig.~\ref{fig:framework}). An engineer can inspect the draft immediately.

\subsection{Deterministic schematic synthesis}
\label{sec:placement}
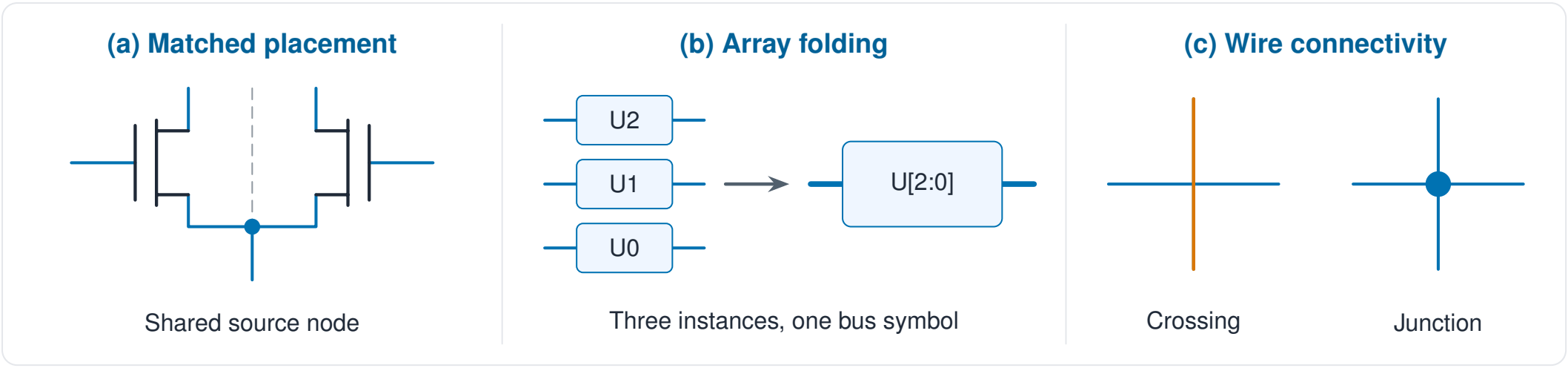
\begin{figure}[!htbp]
\centering
\resizebox{\linewidth}{!}{%
\begin{tikzpicture}[x=1mm,y=1mm,line cap=round,line join=round,
 every node/.style={font=\sffamily\fontsize{7.1}{8.2}\selectfont,inner sep=0pt,text=discInk},
 hdr/.style={font=\sffamily\bfseries\fontsize{8}{9}\selectfont,text=discBlue!85!black},
 wire/.style={draw=discBlue,line width=.8pt},
 fet/.style={draw=discInk,line width=.85pt}]
\draw[discLight,rounded corners=1.4mm] (0,0) rectangle (147,34);
\draw[discLight] (47,2)--(47,32) (100,2)--(100,32);
\node[hdr] at (23.5,30) {(a) Matched placement};
\node[hdr] at (73.5,30) {(b) Array folding};
\node[hdr] at (123.5,30) {(c) Wire connectivity};
\draw[discGray!65,densely dashed] (23.5,26)--(23.5,8);
\foreach \d in {-1,1}{
 \begin{scope}[shift={(23.5,19)},xscale=\d]
 \draw[wire] (6,7)--(6,3) (6,-3)--(6,-6)--(0,-6) (11,0)--(17,0);
 \draw[fet] (6,3)--(9,3) (9,4)--(9,-4) (6,-3)--(9,-3) (11,3.5)--(11,-3.5);
 \end{scope}}
\draw[wire] (23.5,13)--(23.5,8);
\fill[discBlue] (23.5,13) circle (.75);
\node at (23.5,4) {Shared source node};
\foreach \y/\i in {23/2,17/1,11/0}{
 \draw[wire] (51,\y)--(66,\y);
 \path[draw=discBlue,fill=discBgBlue,rounded corners=.6mm] (54,\y-2.3) rectangle (63,\y+2.3);
 \node at (58.5,\y) {U\i};}
\draw[discGray,line width=.9pt,-{Stealth[length=2mm]}] (68,17)--(74,17);
\draw[discBlue,line width=1.5pt] (76,17)--(97,17);
\path[draw=discBlue,fill=discBgBlue,rounded corners=.8mm] (79,13) rectangle (94,21);
\node at (86.5,17) {U[2:0]};
\node at (73.5,4) {Three instances, one bus symbol};
\foreach \x in {112,135}{
 \draw[wire] (\x-8,17)--(\x+8,17);
 \draw[wire] (\x,9)--(\x,25);}
\draw[discOrange,line width=.9pt] (112,9)--(112,25);
\fill[discBlue] (135,17) circle (1.2);
\node at (112,4) {Crossing};
\node at (135,4) {Junction};
\end{tikzpicture}}
\caption{GUARD aligns matched transistors, folds parallel instances while preserving individual bit connections, and uses a dot to distinguish a junction from a crossing.}
\label{fig:placement-example}
\end{figure}

\textbf{From connectivity to structure.} GUARD recognizes 57 analog patterns, including differential pairs, current mirrors, latches, and bandgap cores. Candidate layouts follow current paths vertically and signal flow from left to right while aligning matched devices. Figure~\ref{fig:placement-example}(a) shows a differential pair with a common source node.

\textbf{Hierarchy and arrays.} Each cell retains its own schematic. Parallel instances may share an array symbol if each bus bit maps back to the corresponding instance pin. A chain of identical inverters must keep its serial connections.

\textbf{Wiring.} The router uses orthogonal wires, limits crossings and bends, and marks junctions with dots. Long or high-fanout nets may use labels. If a dense top sheet exceeds the routing budget, GUARD reports a block diagram separately from routed sheets.

\subsection{Constrained AI policy}
\label{sec:loop}
Circuit connectivity alone may leave the direction of a port or the main path through parallel branches unresolved. GUARD constructs a set of admissible decisions $\mathcal A(G,S_0)$ from the netlist and the draft. These decisions can assign port and net roles, select a branch, label a functional group, or make a bounded local adjustment to device placement. The input connectivity is fixed.

Let $\pi_\theta$ denote the foundation model acting as a policy over these choices. For a candidate decision $a$ and a deterministic synthesis engine $\mathcal D$, we write
\begin{equation}
\label{eq:policy}
a\sim\pi_\theta(\,\cdot\mid G,S_0),\qquad a\in\mathcal A(G,S_0),
\end{equation}
\begin{equation}
\label{eq:execute}
S'=\mathcal D(G,a).
\end{equation}
The engine translates $a$ into device positions and routes. Engineers can resolve the same choices interactively. Section~\ref{sec:llm-e2e} separately tests models that place all devices.

\subsection{Verification and acceptance}
\label{sec:admission}
\label{sec:checks}
\textbf{Reading connectivity back from the drawing.} The verifier discards the engine's internal net identifiers and reconstructs connections from wires, junctions, pins, rail symbols, and labels~\cite{weave}. It expands buses and arrays bit by bit. The round-trip check (\texttt{R\_CONN}) compares the resulting terminal groups with the original netlist. A drawing passes $\mathcal V(G,S')$ only if all six checks in Table~\ref{tab:checks} report zero violations.

\begin{table}[!htbp]
\caption{Six verification checks. Every violation count must be zero.}
\label{tab:checks}
\centering
\small
\renewcommand{\arraystretch}{1.15}
\begin{tabular}{@{}l>{\raggedright\arraybackslash}p{.687\linewidth}@{}}
\toprule
\textbf{Check} & \textbf{Violation detected}\\
\midrule
Wire overlap & Segments of different nets share a length of wire.\\
Unintended contact & Distinct nets touch at a corner, endpoint, or T-junction.\\
Connection marks & A gate--drain jumper or junction dot is missing, or an unconnected crossing carries a dot.\\
Pin connectivity & A pin or port does not reach its assigned net.\\
Device coverage & A device is missing or appears more than once.\\
Round trip (\texttt{R\_CONN}) & The reconstructed terminal connections differ from the input netlist, including any individual bit of an array.\\
\bottomrule
\end{tabular}
\end{table}

\textbf{Four-stage acceptance gate.} Each candidate must satisfy four requirements.
\begin{enumerate}[leftmargin=1.5em,itemsep=1pt,topsep=2pt]
\item \textbf{Structural admissibility.} The decision must be consistent with the topology and belong to the allowed set.
\item \textbf{Electrical and geometric validity.} The redrawn schematic must pass $\mathcal V$.
\item \textbf{Layout quality.} The candidate must preserve structural alignment quality where assessed. Across the whole cell, crossings cannot increase, previously symmetric differential pairs and mirrors must remain symmetric, and rail order and structural assertions must be preserved. When these primary measures tie, bends cannot increase and left-to-right flow must be preserved. Fewer crossings can therefore justify extra bends.
\item \textbf{Hierarchy consistency.} Each sheet, including every child sheet, must retain its drawing type.
\end{enumerate}
Let $\mathcal Q(S',S_0)$ denote the quality and hierarchy requirements in stages 3 and 4. For an admissible decision, the output is
\begin{equation}
\label{eq:accept}
S^*=\begin{cases}
S', & \mathcal V(G,S')=1\ \land\ \mathcal Q(S',S_0)=1,\\
S_0, & \text{otherwise}.
\end{cases}
\end{equation}
A candidate may contain only a subset of the model's decisions. Equation~\eqref{eq:accept} therefore allows a useful choice to survive even when the full response fails.

\section{Experimental Evaluation}
\label{sec:experiments}

\subsection{Benchmarks and evaluation protocol}
\label{sec:setup}
We evaluated \nRevFlatCellsTotal{} circuits across three sets, comprising \textit{Golden-\nGoldN} calibration circuits, the \textit{Corpus-\nCorpusN} development set, and the \textit{Fresh-\nFdiscN} set of industrial blocks and testbenches. Every method is scored on every circuit, with failures and 180\,s timeouts counted as the worst outcome. Appendix~\ref{app:protocol} details the data, baselines, and metrics.

\subsection{Comparison with deterministic methods}
\label{sec:main-results}

\begin{table}[!htbp]
\caption{Flat-Cell Comparison Against Deterministic Importers and Graph-Layout Baselines (Unified Failure-Inclusive Evaluator)}
\label{tab:main-comp}
\centering
\fontsize{7.15}{8.8}\selectfont
\setlength{\tabcolsep}{2.1pt}
\renewcommand{\arraystretch}{1.08}
\begin{tabular*}{\textwidth}{@{\extracolsep{\fill}}lccccccccc@{}}
\toprule
\textbf{Method} & \textbf{\texttt{R\_CONN}} & \textbf{Route} & \textbf{Crossings$\downarrow$} & \textbf{Bends$\downarrow$} & \textbf{Detour$\downarrow$} & \textbf{Rail order$\uparrow$} & \textbf{Flow L$\rightarrow$R$\uparrow$} & \textbf{Diff / Mirror} & \textbf{Time$\downarrow$} \\
 & \textbf{\%} & \textbf{cov.\ \%} & \textbf{med [IQR]} & \textbf{med / P75} & \textbf{med} & \textbf{\% (k/n)} & \textbf{\% (k/n)} & \textbf{sym.\ \%$\uparrow$} & \textbf{med} \\
\midrule
\multicolumn{10}{@{}l}{\textit{Corpus-107}: development corpus, WL-deduplicated, Golden-isomorphic removed (45 diff.\ pairs, 70 mirrors)} \\[1pt]
Grid-Stub (\texttt{SpiceIn}-style) & 100.0 & 0.0 & -- & -- & -- & 67.3 (72/107) & 53.6 (45/84) & 0.0 / 0.0 & $<$1\,ms \\
ELK-Layered~\cite{elk,weave} & 99.1 & 94.8 & 5 [1, 12] & 35 / 62 & 1.73 & 55.2 (37/67) & 75.0 (63/84) & 0.0 / 0.0 & 13\,ms \\
Weave~\cite{weave} & 100.0 & 94.8 & 6 [1, 18] & 29 / 51 & 1.55 & 56.7 (38/67) & 75.0 (63/84) & 0.0 / 0.0 & 13\,ms \\
Topo-Grid (same router) & 100.0 & 92.5 & 5 [1, 14] & 19 / 32 & 1.28 & 85.0 (91/107) & 75.0 (63/84) & 80.0 / 42.9 & 58\,ms \\
\textbf{GUARD (rules only)} & 100.0 & 93.8 & \textbf{1 [0, 3]} & \textbf{8 / 13} & \textbf{1.19} & \textbf{99.1 (106/107)} & \textbf{86.9 (73/84)} & \textbf{88.9} / \textbf{98.6} & 67\,ms \\
\midrule
\multicolumn{10}{@{}l}{\textit{Fresh-25}: industrial blocks and testbenches (20 proprietary, 5 synthetic) (12 diff.\ pairs, 54 mirrors; whole-cell multi-sheet)} \\[1pt]
Grid-Stub (\texttt{SpiceIn}-style) & 100.0 & 4.0 & -- & -- & -- & 47.4 (9/19) & 55.6 (5/9) & 0.0 / 0.0 & $<$1\,ms \\
ELK-Layered~\cite{elk,weave} & 72.0 & 89.6 & 20 [1, $\infty$] & 67 / $\infty$ & 1.93 & 33.3 (4/12) & 33.3 (3/9) & 0.0 / 0.0 & 31\,ms \\
Weave~\cite{weave} & 84.0 & 90.7 & 22 [1, 147] & 57 / 192 & 1.83 & 41.7 (5/12) & 44.4 (4/9) & 0.0 / 0.0 & 27\,ms \\
Topo-Grid (same router) & 100.0 & 92.9 & 8 [1, 40] & 20 / 47 & 1.34 & 57.9 (11/19) & 44.4 (4/9) & \textbf{75.0} / 25.9 & 95\,ms \\
\textbf{GUARD (rules only)} & 100.0 & 93.1 & \textbf{2 [0, 17]} & \textbf{13 / 28} & \textbf{1.22} & \textbf{94.7 (18/19)} & \textbf{88.9 (8/9)} & 41.7 / \textbf{87.0} & 97\,ms \\
\bottomrule
\end{tabular*}\par\vspace{2.5pt}
\begin{minipage}{\textwidth}\scriptsize Bold indicates best crossings (median, then P75), bends, detour, rail order, flow, and pair symmetry. Failure-inclusive scoring: any sheet failing \texttt{R\_CONN} counts as worst-case ($\infty$ crossings, bends, and detour; all pairs asymmetric; rail and flow violated). Rail order and flow are evaluated on circuits where applicable on GUARD's sheet. Paired Wilcoxon signed-rank over all cells, GUARD vs.\ Topo-Grid/Weave/ELK: Corpus crossings $p\le\nCpCross$, bends $p\le\nCpBend$; Fresh crossings $p\le\nFpCross$, bends $p\le\nFpBend$.\end{minipage}
\end{table}

\input{figures/bandgap-comparison_pr}

GUARD has the lowest median crossing and bend counts on both sets (Table~\ref{tab:main-comp}). The comparison with \texttt{Topo-Grid} isolates the effect of placement because the two use the same router (Fig.~\ref{fig:bandgap-comparison}).

To control for the use of net labels, we restricted the comparison to the \nPrExplicitWeaveN{} circuits where both GUARD and Weave passed verification and drew every eligible connection explicitly in Corpus-107 and Fresh-25. Relative to Weave, GUARD reduced total crossings by 80.7\% (\nPrExplicitWeaveOtherCross{} to \nPrExplicitWeaveGuardCross) and total bends by 77.8\% (\nPrExplicitWeaveOtherBend{} to \nPrExplicitWeaveGuardBend).

\begin{figure}[!htbp]
\centering
\resizebox{\textwidth}{!}{\begin{tabular}{@{}c@{\hspace{3.0mm}}c@{}}
    {\sffamily\fontsize{7.8}{9.0}\selectfont\textbf{(a) Flat 27-element folded-cascode OTA + CMFB}} &
    {\sffamily\fontsize{7.8}{9.0}\selectfont\textbf{(b) Hierarchical \nPllPages-page PLL top sheet (7 blocks, 15 ports)}} \\[1.2mm]
    \begin{tikzpicture}[baseline=(current bounding box.center)]
        \node[draw=discLight,rounded corners=0.9mm,inner sep=0.7mm,fill=white] {\includegraphics[trim=2bp 138bp 8bp 64bp,clip,height=38.5mm]{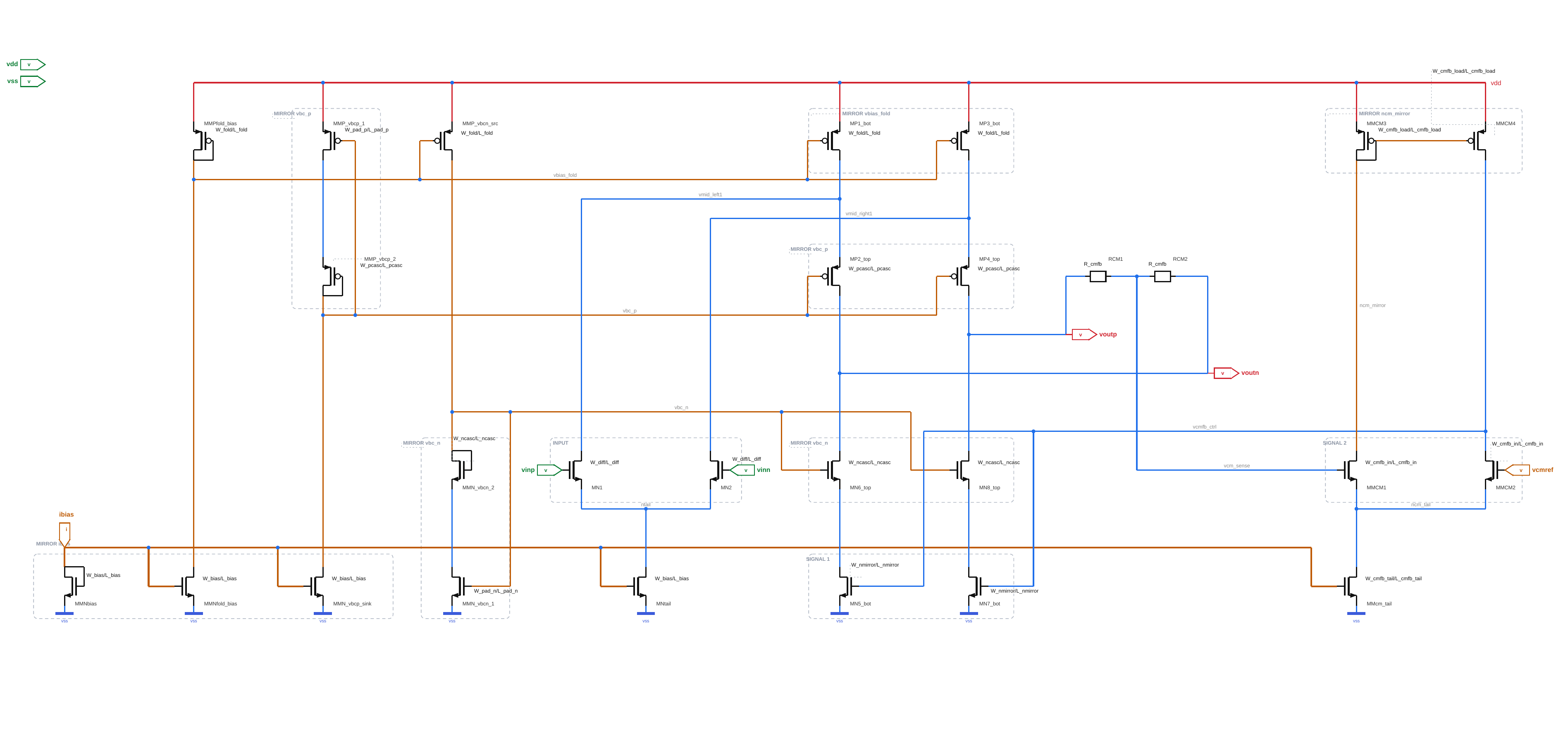}};
    \end{tikzpicture} &
    \begin{tikzpicture}[baseline=(current bounding box.center)]
        \node[draw=discLight,rounded corners=0.9mm,inner sep=0.7mm,fill=white] {\includegraphics[trim=5bp 55bp 5bp 76bp,clip,height=38.5mm]{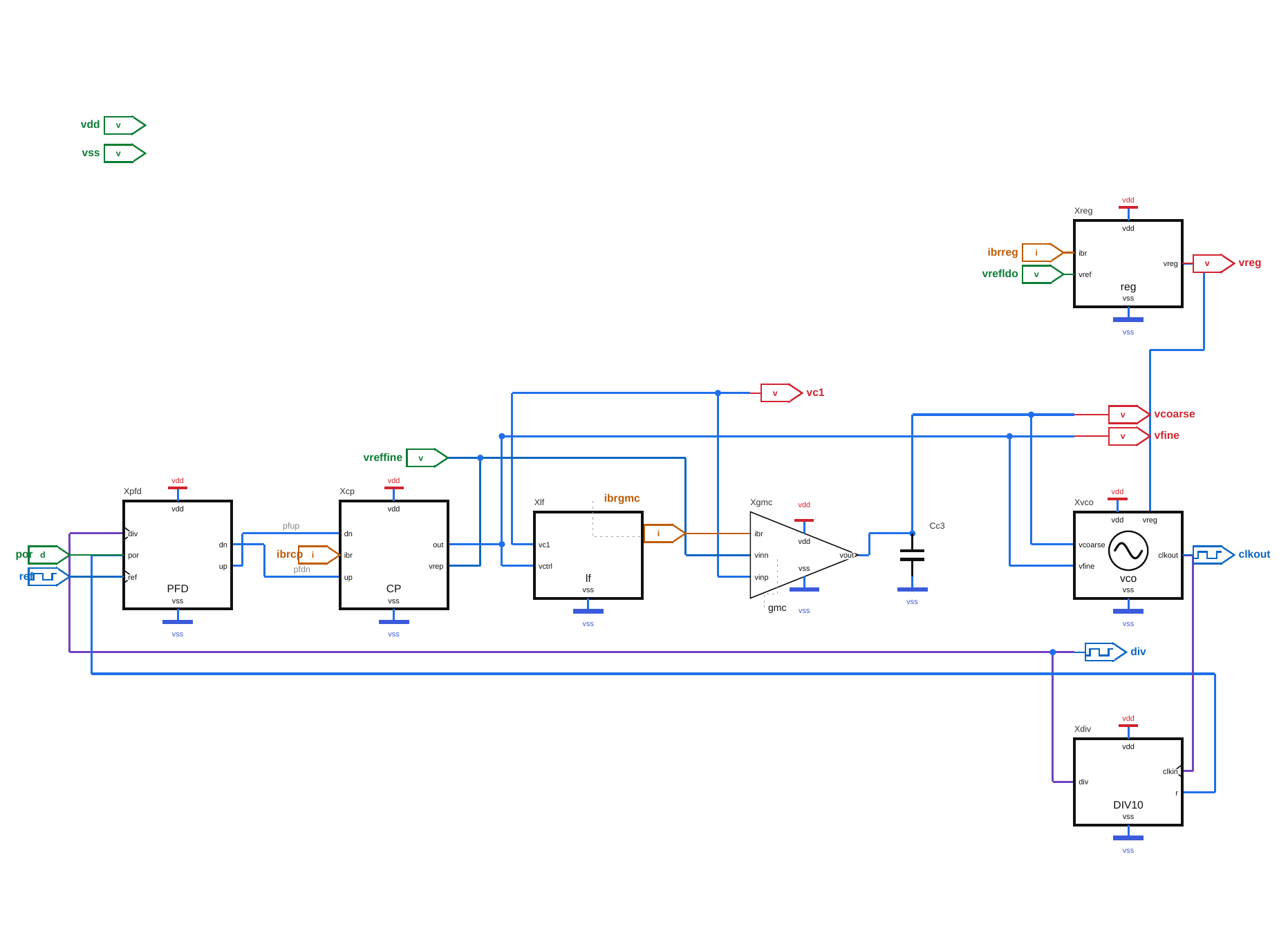}};
    \end{tikzpicture}
\end{tabular}}
\caption{(a) A fully differential folded-cascode OTA with common-mode feedback. (b) A charge-pump PLL with the forward path running left to right and the feedback path returning below it.}
\label{fig:showcase}
\end{figure}

GUARD also keeps current mirrors symmetric far more often than \texttt{Topo-Grid} on both sets, which makes matched branches easy to compare side by side (Fig.~\ref{fig:showcase}(a)).

\FloatBarrier

\subsection{Direct generation and AI placement}
\label{sec:llm-e2e}

\textbf{Direct generation.} Table~\ref{tab:llm-e2e} pools Corpus-107, Fresh-25 and Golden-20. In \texttt{LLM-Direct}, GPT-6.2-Sol produced 136 verified drawings and placed 131 of 188 current mirrors symmetrically. GUARD verified all 152 drawings and placed 176 mirrors symmetrically in a median 75\,ms.

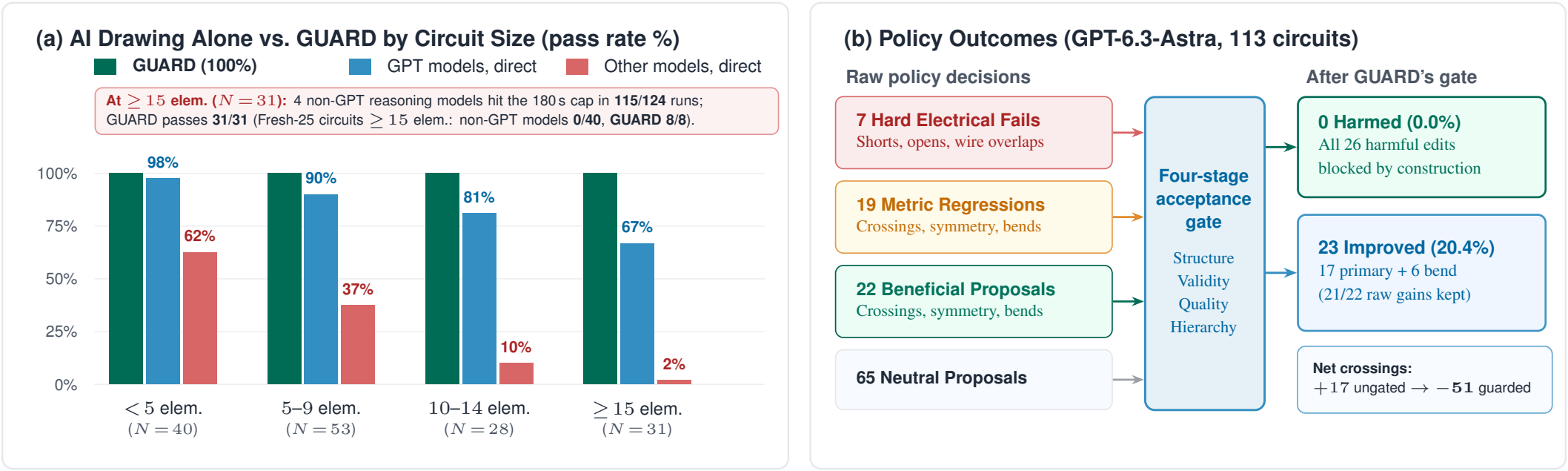
\begin{figure}[!htbp]
\centering
\resizebox{\textwidth}{!}{\begin{tikzpicture}[
    x=1mm,y=1mm,font=\sffamily,
    panel/.style={rounded corners=1.2mm,draw=discLight,fill=white,line width=0.55pt},
    hdr/.style={font=\sffamily\bfseries\fontsize{8.0}{9.4}\selectfont,text=discInk,anchor=north west},
    lbl/.style={font=\sffamily\fontsize{6.3}{7.5}\selectfont,text=discInk},
    val/.style={font=\sffamily\bfseries\fontsize{5.6}{6.6}\selectfont},
]
\draw[panel] (0,0) rectangle (89.5,53.0);
\node[hdr] at (2.6,51.2) {(a) AI Drawing Alone vs.\ GUARD by Circuit Size (pass rate \%)};

\fill[discGreen!80!black] (10.5,44.8) rectangle (13.0,46.6);
\node[lbl,anchor=west] at (13.6,45.7) {\textbf{GUARD (100\%)}};
\fill[discBlue!80] (39.5,44.8) rectangle (42.0,46.6);
\node[lbl,anchor=west] at (42.6,45.7) {GPT models, direct};
\fill[discRed!72] (64.2,44.8) rectangle (66.7,46.6);
\node[lbl,anchor=west] at (67.3,45.7) {Other models, direct};

\node[rounded corners=0.8mm,draw=discRed!50,fill=discRed!6,inner xsep=1.3mm,inner ysep=0.75mm,
      font=\sffamily\fontsize{5.15}{6.1}\selectfont,text=discInk,anchor=north west,text width=75.2mm] at (10.5,43.4)
      {\textcolor{discRed!85!black}{\textbf{At $\ge\!15$ elem.\ ($N\!=\!\nPrScaleBFourN$):}} 4 non-GPT reasoning models hit the 180\,s cap in \textbf{\nPrScaleBFourThinkToK/\nPrScaleBFourThinkRuns} runs;\\
       GUARD passes \textbf{\nPrScaleBFourN/\nPrScaleBFourN} (Fresh-25 circuits $\ge\!15$ elem.: non-GPT models \textbf{\nPrFreshLargeNonGptPass}, \textbf{GUARD 8/8}).};

\foreach \pct/\yy in {0/9.6, 25/15.6, 50/21.6, 75/27.6, 100/33.6} {
    \draw[discLight!70,line width=0.35pt] (10.5,\yy) -- (86.8,\yy);
    \node[font=\sffamily\fontsize{5.7}{6.7}\selectfont,text=n2sMuted,anchor=east] at (9.8,\yy) {\pct\%};
}

\fill[discGreen!80!black] (12.2,9.6) rectangle (16.0,33.6);
\fill[discBlue!80]        (16.4,9.6) rectangle (20.2,{9.6+0.24*\nPrScaleBOneGpt});
\fill[discRed!72]         (20.6,9.6) rectangle (24.4,{9.6+0.24*\nPrScaleBOneNonGpt});
\node[val,text=discBlue!90!black,anchor=south] at (18.3,{9.6+0.24*\nPrScaleBOneGpt}) {\nPrScaleBOneGptRound\%};
\node[val,text=discRed!85!black,anchor=south]  at (22.5,{9.6+0.24*\nPrScaleBOneNonGpt}) {\nPrScaleBOneNonGptRound\%};
\node[lbl,align=center,anchor=north] at (18.3,8.9) {$<\!5$ elem.\\[-0.4mm]{\color{n2sMuted}\fontsize{5.5}{6.3}\selectfont ($N\!=\!40$)}};

\fill[discGreen!80!black] (30.2,9.6) rectangle (34.0,33.6);
\fill[discBlue!80]        (34.4,9.6) rectangle (38.2,{9.6+0.24*\nPrScaleBTwoGpt});
\fill[discRed!72]         (38.6,9.6) rectangle (42.4,{9.6+0.24*\nPrScaleBTwoNonGpt});
\node[val,text=discBlue!90!black,anchor=south] at (36.3,{9.6+0.24*\nPrScaleBTwoGpt}) {\nPrScaleBTwoGptRound\%};
\node[val,text=discRed!85!black,anchor=south]  at (40.5,{9.6+0.24*\nPrScaleBTwoNonGpt}) {\nPrScaleBTwoNonGptRound\%};
\node[lbl,align=center,anchor=north] at (36.3,8.9) {$5\text{--}9$ elem.\\[-0.4mm]{\color{n2sMuted}\fontsize{5.5}{6.3}\selectfont ($N\!=\!53$)}};

\fill[discGreen!80!black] (48.2,9.6) rectangle (52.0,33.6);
\fill[discBlue!80]        (52.4,9.6) rectangle (56.2,{9.6+0.24*\nPrScaleBThreeGpt});
\fill[discRed!72]         (56.6,9.6) rectangle (60.4,{9.6+0.24*\nPrScaleBThreeNonGpt});
\node[val,text=discBlue!90!black,anchor=south] at (54.3,{9.6+0.24*\nPrScaleBThreeGpt}) {\nPrScaleBThreeGptRound\%};
\node[val,text=discRed!85!black,anchor=south]  at (58.5,{9.6+0.24*\nPrScaleBThreeNonGpt}) {\nPrScaleBThreeNonGptRound\%};
\node[lbl,align=center,anchor=north] at (54.3,8.9) {$10\text{--}14$ elem.\\[-0.4mm]{\color{n2sMuted}\fontsize{5.5}{6.3}\selectfont ($N\!=\!28$)}};

\fill[discGreen!80!black] (66.2,9.6) rectangle (70.0,33.6);
\fill[discBlue!80]        (70.4,9.6) rectangle (74.2,{9.6+0.24*\nPrScaleBFourGpt});
\fill[discRed!72]         (74.6,9.6) rectangle (78.4,{9.6+0.24*\nPrScaleBFourNonGpt});
\node[val,text=discBlue!90!black,anchor=south]  at (72.3,{9.6+0.24*\nPrScaleBFourGpt}) {\nPrScaleBFourGptRound\%};
\node[val,text=discRed!85!black,anchor=south]   at (76.5,{9.6+0.24*\nPrScaleBFourNonGpt}) {\nPrScaleBFourNonGptRound\%};
\node[lbl,align=center,anchor=north] at (72.3,8.9) {$\ge\!15$ elem.\\[-0.4mm]{\color{n2sMuted}\fontsize{5.5}{6.3}\selectfont ($N\!=\!31$)}};

\draw[panel] (92.0,0) rectangle (178.0,53.0);
\node[hdr] at (94.6,51.2) {(b) Policy Outcomes (GPT-6.3-Astra, \nArbAstraN{} circuits)};

\node[font=\sffamily\bfseries\fontsize{6.6}{7.8}\selectfont,text=n2sMuted,anchor=west] at (94.8,44.4) {Raw policy decisions};

\node[rounded corners=0.9mm,draw=discRed!70,fill=discRed!9,minimum width=31.5mm,minimum height=8.2mm,anchor=north west] (u1) at (94.8,42.4) {};
\node[font=\sffamily\bfseries\fontsize{6.4}{7.5}\selectfont,text=discRed!85!black,align=left,anchor=west] at (96.0,38.3)
    {\nArbAstraRawHardFail{} Hard Electrical Fails\\[-0.3mm]{\normalfont\fontsize{5.4}{6.3}\selectfont Shorts, opens, wire overlaps}};

\node[rounded corners=0.9mm,draw=discOrange!75,fill=discBgAmber,minimum width=31.5mm,minimum height=8.2mm,anchor=north west] (u2) at (94.8,32.8) {};
\node[font=\sffamily\bfseries\fontsize{6.4}{7.5}\selectfont,text=discOrange!90!black,align=left,anchor=west] at (96.0,28.7)
    {\nPrArbAstraRawDegradeOnly{} Metric Regressions\\[-0.3mm]{\normalfont\fontsize{5.35}{6.2}\selectfont Crossings, symmetry, bends}};

\node[rounded corners=0.9mm,draw=discGreen!70!black,fill=discBgGreen,minimum width=31.5mm,minimum height=8.2mm,anchor=north west] (u3) at (94.8,23.2) {};
\node[font=\sffamily\bfseries\fontsize{6.4}{7.5}\selectfont,text=discGreen!85!black,align=left,anchor=west] at (96.0,19.1)
    {\nPrArbAstraRawImprTot{} Beneficial Proposals\\[-0.3mm]{\normalfont\fontsize{5.4}{6.3}\selectfont Crossings, symmetry, bends}};

\node[rounded corners=0.9mm,draw=discLight,fill=discBgBlue!50,minimum width=31.5mm,minimum height=6.8mm,anchor=north west] (u4) at (94.8,13.6) {};
\node[font=\sffamily\bfseries\fontsize{6.2}{7.3}\selectfont,text=discInk,align=left,anchor=west] at (96.0,10.2)
    {\nPrArbAstraRawNeutral{} Neutral Proposals};

\node[rounded corners=1.1mm,draw=discBlue!80,fill=discBlue!10,line width=0.7pt,
      minimum width=13.6mm,minimum height=35.6mm,anchor=north west] (gate) at (130.0,42.4) {};
\node[font=\sffamily\bfseries\fontsize{6.3}{7.4}\selectfont,text=discBlue!90!black,align=center] at (136.8,24.6)
    {Four-stage\\acceptance\\gate\\[1.5mm]{\normalfont\fontsize{5.4}{6.6}\selectfont Structure}\\{\normalfont\fontsize{5.4}{6.6}\selectfont Validity}\\{\normalfont\fontsize{5.4}{6.6}\selectfont Quality}\\{\normalfont\fontsize{5.4}{6.6}\selectfont Hierarchy}};

\node[font=\sffamily\bfseries\fontsize{6.6}{7.8}\selectfont,text=n2sMuted,anchor=west] at (147.2,44.4) {After GUARD's gate};

\node[rounded corners=0.9mm,draw=discGreen!80!black,fill=discBgGreen,line width=0.65pt,
      minimum width=28.2mm,minimum height=11.4mm,anchor=north west] (g1) at (147.4,42.4) {};
\node[font=\sffamily\bfseries\fontsize{6.6}{7.7}\selectfont,text=discGreen!85!black,align=left,anchor=west] at (148.6,36.7)
    {0 Harmed (0.0\%)\\[-0.2mm]{\normalfont\fontsize{5.5}{6.4}\selectfont All \nPrArbAstraRawHarm{} harmful edits}\\{\normalfont\fontsize{5.5}{6.4}\selectfont blocked by construction}};

\node[rounded corners=0.9mm,draw=discBlue!75,fill=discBgBlue,line width=0.65pt,
      minimum width=28.2mm,minimum height=13.2mm,anchor=north west] (g2) at (147.4,29.0) {};
\node[font=\sffamily\bfseries\fontsize{6.6}{7.7}\selectfont,text=discBlue!90!black,align=left,anchor=west] at (148.6,22.4)
    {\nArbAstraGuardBetter{} Improved (\nArbAstraGuardBetterPct\%)\\[-0.2mm]{\normalfont\fontsize{5.5}{6.4}\selectfont \nPrArbAstraStrictImpr{} primary + \nPrArbAstraBendTieImpr{} bend}\\{\normalfont\fontsize{5.5}{6.4}\selectfont (\nPrArbAstraRetainedRaw/\nPrArbAstraRawImprTot{} raw gains kept)}};

\node[rounded corners=0.9mm,draw=discBlue!60,fill=discBgBlue!45,minimum width=29.0mm,minimum height=7.6mm,anchor=north west] (g3) at (147.4,14.0) {};
\node[font=\sffamily\fontsize{5.15}{6.2}\selectfont,text=discInk,align=left,anchor=west] at (148.0,10.2)
    {\textbf{Net crossings:}\\$+\nArbAstraRawdCrossPlain$ ungated $\rightarrow$ $\mathbf{\nArbAstraGuarddCross}$ guarded};

\draw[-{Stealth[length=1.4mm]},line width=0.65pt,discRed!75] (u1.east) -- (gate.west |- u1.east);
\draw[-{Stealth[length=1.4mm]},line width=0.65pt,discOrange!85] (u2.east) -- (gate.west |- u2.east);
\draw[-{Stealth[length=1.4mm]},line width=0.65pt,discGreen!80!black] (u3.east) -- (gate.west |- u3.east);
\draw[-{Stealth[length=1.4mm]},line width=0.65pt,discInk!45] (u4.east) -- (gate.west |- u4.east);

\draw[-{Stealth[length=1.5mm]},line width=0.7pt,discGreen!80!black] (gate.east |- g1.west) -- (g1.west);
\draw[-{Stealth[length=1.5mm]},line width=0.7pt,discBlue!80] (gate.east |- g2.west) -- (g2.west);
\end{tikzpicture}}
\caption{(a) AI models drawing on their own fail more often as circuits grow, while GUARD passes every circuit. (b) The four-stage acceptance gate prevents all \nPrArbAstraRawHarm{} regressions and yields \nArbAstraGuardBetter{} improvements under Section~\ref{sec:admission}.}
\label{fig:llm-scaling}
\end{figure}
\begin{table}[!htbp]
\centering
\caption{Selected results on 152 circuits, sorted by pass rate within each task. Full model list in Table~\ref{tab:llm-appendix}.}
\label{tab:llm-e2e}
\small\sffamily
\setlength{\tabcolsep}{2pt}
\renewcommand{\arraystretch}{1.19}
\newcommand{\prPass}[1]{%
  \tikz[baseline=-.25ex,x=.136mm,y=1mm]{%
    \fill[discLight] (0,0) rectangle (100,1.35);
    \fill[discBlue] (0,0) rectangle (#1,1.35);}%
  \hspace{1mm}\makebox[12mm][r]{#1\%}}
\newcommand{\prGroup}[1]{\midrule
  \multicolumn{6}{@{}l}{\color{discBlue!80!black}\bfseries #1}\\[1pt]}
\newcommand{\prDirectGroup}{\prGroup{AI draws the entire schematic}}
\newcommand{\prPlaceGroup}{\prGroup{AI places devices, GUARD routes the wires}}
\newcommand{\prGuardGroup}{\prGroup{GUARD draws and verifies the schematic}}
\newcommand{\prRules}{GUARD alone}
\def\prModelRows{%
\prDirectGroup
GPT-6.2-Sol & \prPass{89.5} & 19.7\% & 69.7\% & 33.0\,s & 3.35k \\
GPT-6.3-Astra & \prPass{74.3} & 21.1\% & 45.7\% & 22.0\,s & 2.96k \\
MiniMax-M4 & \prPass{56.6} & 33.6\% & 11.2\% & 129.4\,s & 8.00k \\
Claude-Opus-5.5 & \prPass{49.3} & 25.7\% & 10.1\% & 125.5\,s & 3.73k \\
DeepSeek-V4.1-Flash & \prPass{38.8} & 19.1\% & 3.7\% & 180.0\,s & 12.81k \\
Kimi-K3.1 & \prPass{11.8} & 11.8\% & 1.1\% & 180.1\,s & 2.70k \\
GLM-5.3 & \prPass{2.0} & 2.0\% & 0.0\% & 13.4\,s & 2.21k \\
\prPlaceGroup
GPT-6.3-Astra & \prPass{93.4} & 22.4\% & 75.5\% & 10.5\,s & 1.45k \\
GPT-6.2-Sol & \prPass{92.1} & 22.4\% & 70.2\% & 10.9\,s & 1.51k \\
GLM-5.3 & \prPass{91.4} & 19.1\% & 43.6\% & 4.4\,s & 0.82k \\
\prGuardGroup
\prRules & \prPass{100.0} & 42.1\% & 93.6\% & 0.075\,s & 0 \\
}

\begin{tabular*}{\linewidth}{@{\extracolsep{\fill}}lccccc@{}}
\toprule
\textbf{Model / method} &
\textbf{Pass rate $\uparrow$} &
\shortstack{\textbf{Pass with}\\\textbf{no crossings $\uparrow$}} &
\shortstack{\textbf{Symmetric}\\\textbf{mirrors $\uparrow$}} &
\shortstack{\textbf{Median}\\\textbf{time $\downarrow$}} &
\shortstack{\textbf{Median}\\\textbf{tokens $\downarrow$}}\\
\prModelRows
\bottomrule
\end{tabular*}
\par\smallskip
\begin{minipage}{\linewidth}\normalfont\footnotesize
Both pass rates use all 152 circuits. A pass requires correct connectivity and geometry. The second rate also requires zero wire crossings. Mirror symmetry counts aligned pairs out of 188, with failures scoring zero. Times include failures and timeouts. Tokens are medians over metered calls only (k = 1,000). Token counts include different prompt overheads. Only the first two groups deduct the Codex CLI wrapper where applicable (Table~\ref{tab:llm-appendix}).
\end{minipage}

\par\smallskip
\begin{minipage}{\linewidth}\normalfont\footnotesize
The 180\,s budget is a timeout threshold. Recorded wall time includes the delay in detecting a timeout, which accounts for Kimi-K3.1's median of 180.1\,s.
\end{minipage}
\end{table}

\textbf{AI placement with deterministic routing.} When the model chose device positions and GUARD routed the wires (\texttt{LLM-Place}), GPT-6.3-Astra passed verification on 142 circuits, up from 113 in direct generation. GLM-5.3 improved from 3 to 139. GPT-6.2-Sol rose from 136 to 140 while its median time fell from 33.0\,s to 10.9\,s. With deterministic routing, GLM-5.3 achieved a median time of 4.4\,s.

\textbf{Deterministic baseline.} The last row reports GUARD without AI. Section~\ref{sec:gate-results} measures how much a constrained policy can improve these verified drafts.

\textbf{Circuit size.} Direct generation became less reliable as circuits grew (Fig.~\ref{fig:llm-scaling}(a)). On circuits with at least 15 elements, four non-GPT reasoning models timed out in \nPrScaleBFourThinkToK{} of \nPrScaleBFourThinkRuns{} runs.

\FloatBarrier
\subsection{Hierarchical circuits and Virtuoso export}
\label{sec:hier-results}

GUARD routed 72 of \nRevHierPagesTotal{} pages across three chips and produced a verified block diagram for the remaining page. Table~\ref{tab:hier-ablation} in Appendix~\ref{app:hier} gives the per-chip results and component ablations.

\textbf{Virtuoso export.} GUARD generated SKILL scripts and checked the $0.0625$-inch grid offline for \nPrOaAllOk{} of the \nRevFlatCellsTotal{} cells. The remaining 18 needed BJT, inductor, or probe symbols absent from the CMOS test library. An independent pin-to-wire check (\texttt{netproof}) covered \nPrOaNetproofOk{} single-sheet CMOS cells. The other 27 exported cells require extraction in Virtuoso with the target PDK.

\section{AI Policy and Verification}
\label{sec:gate-results}

\subsection{What does verification change?}
The placement experiment asks a model to position every device. Here the model starts with a verified schematic and chooses among the remaining structural alternatives. Of the \nRevFlatCellsTotal{} circuits, \nGateCells{} raised at least one open question. We compare the same policy decisions with and without the acceptance gate, using the deterministic draft of each circuit as its reference (Fig.~\ref{fig:llm-scaling}(b) and Table~\ref{tab:llm-gate}).

\textbf{Effect of the gate.} Applying GPT-6.3-Astra's decisions directly would have degraded \nPrArbAstraRawHarm{} drawings, including \nArbAstraRawHardFail{} with shorts, opens, or wire overlaps. The four-stage acceptance gate prevented all \nPrArbAstraRawHarm{} regressions under the criteria in Section~\ref{sec:admission}. It retained \nPrArbAstraRetainedRaw{} of the \nPrArbAstraRawImprTot{} initial improvements and recovered \nPrArbAstraRescuedRaw{} more by accepting useful parts of mixed responses.

\textbf{Where the policy helps.} Of the \nArbAstraGuardBetter{} improved circuits, 14 had fewer crossings, three gained a symmetric differential pair, and six had fewer bends with the primary measures unchanged. Seven of the \nFreshNontriv{} Fresh-25 circuits with at least five elements accounted for \nPrFreshCrossSaved{} of the \nPrFreshCrossSavedTotal{} crossings removed. In one circuit, crossings fell from 22 to 12.

\subsection{AI improvement rates vary across models}
Under the same gate, GPT-6.3-Astra improved \nArbAstraGuardBetterPct\% of the \nGateCells{} circuits, compared with \nArbSolGuardBetterPct\% for GPT-6.1-Sol (paired exact McNemar test, $p=\nPrArbAstraVsSolP$). DeepSeek-V4.1-Flash improved \nArbDsGuardBetterPct\% of 339 trials across three runs per circuit. The models used different interfaces and sampling settings (Appendix~\ref{sec:appendix}), so these rates characterize the tested configurations.

\textbf{On-demand refinement.} Engineers can inspect the verified draft after a median of 75\,ms. With refinement enabled across the benchmark, the median time was 22.8\,s, comparable to 22.0\,s for direct generation by GPT-6.3-Astra.

\subsection{How a port decision changes a drawing}
In a separate experiment on Golden-20, we anonymized every non-supply port. With the policy resolving ambiguous port roles and branch choices, GUARD reduced total bends while keeping total crossings unchanged.

\begin{figure}[!htbp]
\centering
\resizebox{\linewidth}{!}{\begin{tabular}{@{}c@{\hspace{5.0mm}}c@{}}
    {\sffamily\fontsize{8.0}{9.4}\selectfont\textbf{(a) Deterministic draft $S_0$ (3 crossings, 13 bends)}} &
    {\sffamily\fontsize{8.0}{9.4}\selectfont\textbf{(b) GUARD after the port decision (2 crossings, 7 bends)}} \\[1.2mm]
    \begin{tikzpicture}[baseline=(current bounding box.center)]
        \node[draw=discLight,rounded corners=0.9mm,inner sep=0.7mm,fill=white] {\includegraphics[scale=0.39]{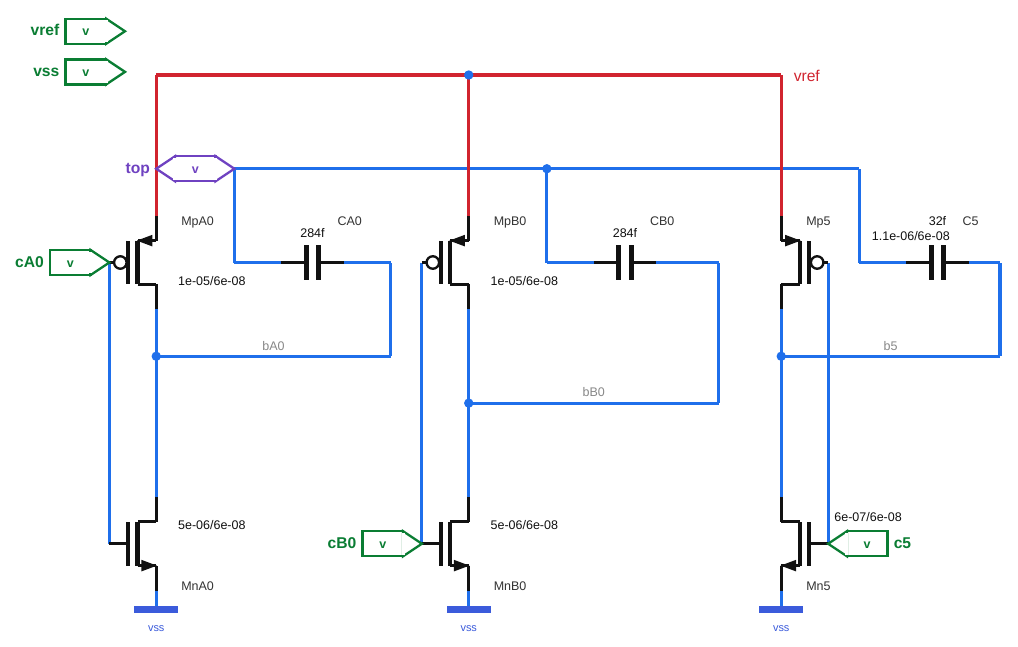}};
    \end{tikzpicture} &
    \begin{tikzpicture}[baseline=(current bounding box.center)]
        \node[draw=discLight,rounded corners=0.9mm,inner sep=0.7mm,fill=white] {\includegraphics[scale=0.39]{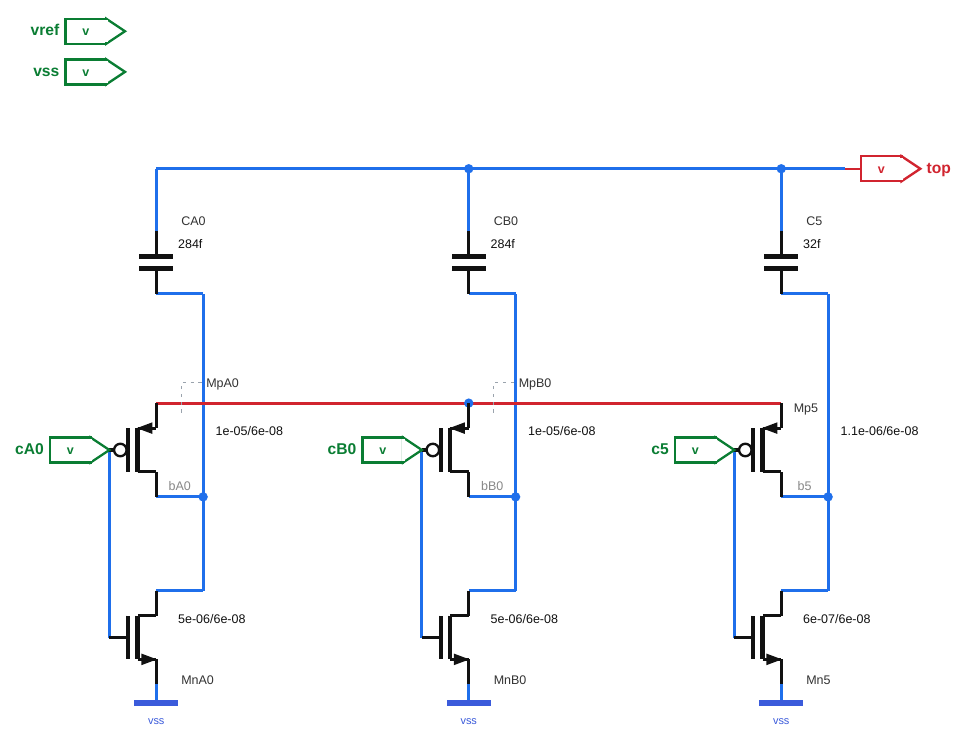}};
    \end{tikzpicture}
\end{tabular}}
\caption{A capacitive-DAC slice with three bit cells, shown at the same scale. (a) Initial layout, with the shared top plate \texttt{top} drawn as a bidirectional port. (b) GUARD realigns the cells after the policy selects \texttt{top} as the output.}
\label{fig:case-study}
\end{figure}

\FloatBarrier
Figure~\ref{fig:case-study} illustrates the effect of a single port decision in a capacitive DAC. Three capacitors share the top plate \texttt{top}, and an inverter drives each bottom plate. The deterministic draft treats \texttt{top} as bidirectional. DeepSeek-V4.1-Flash identifies it as the DAC output and assigns roles to three internal nets. The model proposes no device moves.

We replayed these decisions separately. The three internal net roles alone left the drawing at 3 crossings and 13 bends. The port direction alone was sufficient for GUARD to align the three bit cells, place each capacitor above its driver, and verify the result. Crossings fell to 2 and bends to 7, the same outcome as with all four decisions.

\section{Conclusion}
\label{sec:conclusion}
GUARD separates two tasks in netlist-to-schematic synthesis. A constrained AI policy infers design intent where connectivity leaves several choices open. A deterministic engine turns those choices into geometry and checks the drawing against the input netlist. With deterministic routing, all three models tested in both drawing modes passed verification on at least 91\% of the circuits. Starting from verified drafts, GPT-6.3-Astra improved \nArbAstraGuardBetterPct\% of the circuits with open questions while the gate preserved the specified quality constraints. The capacitor DAC illustrates why this division of work is useful. A single port decision can change the organization of an entire array.

\FloatBarrier
\clearpage
\bibliographystyle{IEEEtran}
\begingroup
\setlength{\parskip}{2pt}
\raggedright
\bibliography{references}
\endgroup
\clearpage
\appendix
\section{Contributions}
\label{sec:contributions}
The listing of contributors is in alphabetical order based on their last names.

\subsection{Project Lead}
Linyang Li

\subsection{Core Contributors}
Jianqiu Chen, Hongwei Fang, Jialin Lu

\subsection{Contributors}
Jie Chen, Peiji Li, Siqi Li, Jianze Liang, Wenjin Mai, Jianxi Xue

\section{Benchmarks, data sources, and evaluation metrics}
\label{app:protocol}
\begingroup\linespread{1}\fontsize{9}{10.5}\selectfont\setlength{\parskip}{2pt}\setlength{\intextsep}{6pt}

We evaluated \nRevFlatCellsTotal{} flat cells (\nRevFlatElemsTotal{} elements) in three disjoint sets and three hierarchical chips (\nRevHierPagesTotal{} pages).
\begin{itemize}[leftmargin=1.4em,itemsep=1pt,topsep=1pt,parsep=0pt]
\item \textit{Golden-\nGoldN} contains hand-curated calibration circuits with structural assertions.
\item \textit{Corpus-\nCorpusN} contains 97 textbook circuits and 10 internal blocks used to develop the placement rules. We removed duplicate topologies and any overlap with \textit{Golden-\nGoldN}.
\item \textit{Fresh-\nFdiscN} contains 16 industrial blocks and nine testbenches. Of the 25 netlists, 20 are proprietary and five are synthetic test cases intended for release. We used this set for regression testing during development and excluded one source design that prompted a routing fix.
\item The chips are a \nPllPages-page charge-pump PLL, a \nSarPages-page 10-bit SAR ADC, and the public ISCAS-89 \texttt{s510} logic benchmark (\nSynPages{} pages).
\end{itemize}
We plan to open-source the {\ttfamily netlist2sch-benchmark} archive soon. It will include 132 PDK-anonymized netlists, the PLL and \texttt{s510}, reference device pairs, prompts, evaluation logs, and verification scripts. The other 20 netlists and the SAR ADC are proprietary and will not be released.

\textbf{Baselines.} We compare \texttt{Grid-Stub} (a \texttt{SpiceIn}-style grid with net labels), \texttt{ELK-Layered}~\cite{elk}, Weave~\cite{weave}, and \texttt{Topo-Grid}, which uses GUARD's symbols and router without its analog placement rules. Code for Hsu and Lin~\cite{hsu2022} was unavailable. Eight models drew complete schematics and four supplied placements (Table~\ref{tab:llm-appendix}). Within each task, all models received the same prompt and example, with a 180\,s limit per cell. Table~\ref{tab:llm-e2e} reports selected drawing results. Table~\ref{tab:llm-appendix} also includes GPT-6.1-Sol in direct generation and DeepSeek-V4-Flash in placement. Only three model versions were tested in both modes. Table~\ref{tab:llm-gate} reports the separate policy experiments in Section~\ref{sec:gate-results}.

\textbf{Scoring.} An evaluator independent of the placement engine scores each cell across all pages. Wire coverage is the fraction of eligible non-supply connections drawn explicitly. We count crossings and bends and divide wire length by the sum of pin bounding-box half-perimeters to measure detour. Rail order requires PMOS and supply symbols above NMOS and ground. Inputs should lie to the left of outputs on average. A symmetric pair must share a row on the same page with mirrored terminals. Connectivity failures, dangling pins, and timeouts receive the worst score ($\infty$ crossings, bends, and detour, with symmetry, rail order, and flow all failed). We include these cells in all quantiles. \texttt{Grid-Stub} serves only as a label-based reference.

\par\endgroup
\clearpage
\section{Hierarchical circuits and component ablations}
\label{app:hier}

\begin{table}[!htbp]
\caption{Hierarchical Mixed-Signal ICs and Cell-Level Component Ablations}
\label{tab:hier-ablation}
\centering
\fontsize{8.6}{11}\selectfont
\setlength{\tabcolsep}{2.2pt}
\renewcommand{\arraystretch}{1.30}
\begin{tabular*}{\textwidth}{@{\extracolsep{\fill}}lcccccc@{}}
\toprule
\multicolumn{7}{@{}l}{\textbf{(a) Hierarchical ICs} (all routed pages \& fallbacks pass \texttt{R\_CONN} with 0 hard violations)} \\
\midrule
\textbf{Design / mode} & \textbf{Pages} & \textbf{Routed} & \textbf{Drawn} & \textbf{Crossings} & \textbf{Max} & \textbf{Wall} \\
 & \textbf{(subckts)} & \textbf{pages} & \textbf{symbols} & \textbf{/ bends} & \textbf{AR} & \textbf{time (s)} \\
\midrule
Charge-pump PLL & 17 (19) & 17/17 & 122 & 50 / 190 & 2.8 & 11.1 \\
10-bit SAR ADC, w/o array folding & 41 (47) & 40/41 & 909 & 716 / 1,110 & 159.3 & 185.4$^{\dagger}$ \\
\quad $\hookrightarrow$ \textbf{Same 40 pages, GUARD (matched pair)} & 40 & \textbf{40/40} & \textbf{595} & \textbf{155 / 600} & \textbf{12.8} & -- \\
\textbf{10-bit SAR ADC, GUARD (all 41 pages)} & 41 (47) & \textbf{41/41} & \textbf{632} & \textbf{376 / 820} & \textbf{12.8} & \textbf{28.9} \\
\quad $\hookrightarrow$ SAR top page with folding & 1 & 1/1 & 9 & 4 / 17 & 2.25 & 0.8 \\
ISCAS-89 \texttt{s510} CMOS logic$^{\ddagger}$ & 15 (15) & 14/15 + 1 fb & 298 & 0 / 36 & 86.6 & 9.2 \\
\bottomrule
\end{tabular*}\par\vspace{3.0mm}
\begin{tabular*}{\textwidth}{@{\extracolsep{\fill}}lcccc@{}}
\toprule
\multicolumn{5}{@{}l}{\textbf{(b) Placement and routing on Corpus-107} (totals across all 107 cells)} \\
\midrule
\textbf{Pipeline variant} & \textbf{Total} & \textbf{Total} & \textbf{Pair symmetry} & \textbf{Hard-check} \\
 & \textbf{crossings$\downarrow$} & \textbf{bends$\downarrow$} & \textbf{\% (k/n)$\uparrow$} & \textbf{pass \%} \\
\midrule
Topo-Grid (same router, no analog placement rules) & 1,230 & 2,437 & 57.4 (66/115) & 100.0 \\
Structural placement without pattern grouping & 406 & 1,145 & 83.5 (96/115) & 100.0 \\
GUARD without signal-flow ordering & 336 & \textbf{977} & \textbf{94.8 (109/115)} & 100.0 \\
GUARD without bend reduction & 326 & 997 & \textbf{94.8 (109/115)} & 100.0 \\
\textbf{GUARD full deterministic engine} & \textbf{319} & 979 & \textbf{94.8 (109/115)} & \textbf{100.0} \\
\bottomrule
\end{tabular*}\par\vspace{2.5pt}
\begin{minipage}{\textwidth}\footnotesize
AR denotes aspect ratio. The unfolded SAR top page contains 31 symbols, 138 crossings and 76 bends.\par
$^{\dagger}$Without folding, the capacitor DAC page timed out at 180\,s. Totals cover the other 40 pages.\par
$^{\ddagger}$The \texttt{s510} top sheet is a verified block diagram (\texttt{1 fb}).\end{minipage}
\end{table}

Table~\ref{tab:hier-ablation}(a) summarizes the three chips. On the PLL top sheet, the feedback divider sits below the forward path (Fig.~\ref{fig:showcase}(b)). Array folding let the SAR ADC capacitor bank route within the time limit, although crossings rose on one core page. GUARD routed 14 of the 15 \texttt{s510} pages and returned a verified block diagram for the dense top sheet.

\label{sec:ablations}
\textbf{Ablations.} On Corpus-107, the full engine reduces crossings from 1,230 to 319 and increases symmetric pairs from 66 to 109 out of 115 relative to \texttt{Topo-Grid} (Table~\ref{tab:hier-ablation}(b)). All variants pass the hard checks.

\clearpage
\section{Extended Foundation-Model Diagnostics}
\label{sec:appendix}

Table~\ref{tab:llm-appendix} breaks down failures and token use by model. In direct generation, GLM-5.3 often finished quickly but produced shorts or opens. Several reasoning models instead ran out of time.

With GUARD routing the wires, none of the four placement models produced shorts. Crowded or overlapping device positions could still leave pins unconnected.

\begin{table}[!htbp]
\caption{Detailed Failure-Mode Breakdown, Access Harness, and Token Consumption Across All Evaluated LLM Configurations}
\label{tab:llm-appendix}
\centering
\fontsize{7.4}{9.0}\selectfont
\setlength{\tabcolsep}{2.0pt}
\renewcommand{\arraystretch}{1.07}
\begin{tabular*}{\textwidth}{@{\extracolsep{\fill}}lccccccc@{}}
\toprule
 & \multicolumn{4}{c}{\textbf{Corpus-107}} & \multicolumn{2}{c}{\textbf{Fresh-25 Suite}} & \textbf{Golden-20} \\
\cmidrule(lr){2-5}\cmidrule(lr){6-7}\cmidrule(l){8-8}
\textbf{Model / Mode} & \textbf{\texttt{R\_CONN} /} & \textbf{S / O / T$^*$} & \textbf{Time} & \textbf{Tokens$^\dagger$} & \textbf{\texttt{R\_CONN} /} & \textbf{Tokens} & \textbf{\texttt{R\_CONN} /} \\
 & \textbf{Hard \%} & \textbf{counts} & \textbf{med} & \textbf{med / mean} & \textbf{Hard \%} & \textbf{med / mean} & \textbf{Hard \%} \\
\midrule
\multicolumn{8}{@{}l}{\textit{End-to-End Direct Schematic Generation (\texttt{LLM-Direct})}} \\[1pt]
GLM-5.3$^*$$^{\mathrm{a}}$ & 1.9 / 1.9 & 48 / 41 / 0 & 12.0\,s & 2.1k / 7.8k & 4.0 / 4.0 & 2.1k / 6.4k & 0.0 / 0.0 \\
Kimi-K3.1$^{\mathrm{a}}$ & 13.1 / 13.1 & 0 / 0 / 93 & 180\,s & 2.6k / 2.3k & 16.0 / 16.0 & 3.6k / 3.7k & 0.0 / 0.0 \\
DeepSeek-V4.1-Flash$^{\mathrm{a}}$ & 44.9 / 44.9 & 0 / 3 / 55 & 180\,s & 12.5k / 13.3k & 44.0 / 44.0 & 15.4k / 15.9k & 0.0 / 0.0 \\
Claude-Opus-5.5$^{\mathrm{b}}$ & 51.4 / 51.4 & 0 / 6 / 46 & 108\,s & 4.2k / 6.8k & 52.0 / 52.0 & 4.1k / 7.5k & 35.0 / 35.0 \\
MiniMax-M4$^{\mathrm{b}}$ & 68.2 / 68.2 & 0 / 6 / 28 & 97.8\,s & 8.8k / 9.6k & 44.0 / 44.0 & 3.9k / 6.7k & 10.0 / 10.0 \\
GPT-6.3-Astra$^{\mathrm{c}}$ & 79.4 / 79.4 & 1 / 22 / 0 & 20.4\,s & 3.0k / 3.0k & 68.0 / 68.0 & 3.1k / 3.7k & 55.0 / 55.0 \\
GPT-6.1-Sol$^{\mathrm{a}}$ & 92.5 / 92.5 & 1 / 7 / 0 & 25.7\,s & 2.6k / 2.7k & 96.0 / 96.0 & 3.0k / 3.5k & 90.0 / 90.0 \\
GPT-6.2-Sol$^{\mathrm{c}}$ & 93.5 / 93.5 & 1 / 6 / 0 & 28.9\,s & 3.2k / 3.4k & 84.0 / 84.0 & 3.2k / 4.1k & 75.0 / 75.0 \\
\midrule
\multicolumn{8}{@{}l}{\textit{Router-Assisted Placement (\texttt{LLM-Place}, verified \texttt{mirror} orientation wiring)}} \\[1pt]
GLM-5.3$^*$$^{\mathrm{a}}$ & 91.6 / 91.6 & 0 / 9 / 0 & 4.1\,s & 0.8k / 0.9k & 88.0 / 88.0 & 1.0k / 2.7k & 95.0 / 95.0 \\
GPT-6.2-Sol$^{\mathrm{c}}$ & 91.6 / 91.6 & 0 / 9 / 0 & 10.3\,s & 1.5k / 1.4k & 88.0 / 88.0 & 1.7k / 2.3k & 100.0 / 100.0 \\
GPT-6.3-Astra$^{\mathrm{c}}$ & 92.5 / 92.5 & 0 / 8 / 0 & 9.6\,s & 1.4k / 1.3k & 92.0 / 92.0 & 1.4k / 2.2k & 100.0 / 100.0 \\
DeepSeek-V4-Flash$^{\mathrm{a}}$ & 94.4 / 94.4 & 0 / 5 / 0 & 4.0\,s & 1.3k / 1.7k & 76.0 / 76.0 & 1.9k / 2.8k & 100.0 / 100.0 \\
\midrule
\textbf{GUARD (rules only)} & \textbf{100.0 / 100.0} & \textbf{0 / 0 / 0} & \textbf{\nCdiscRt\,ms} & \textbf{0} & \textbf{100.0 / 100.0} & \textbf{0} & \textbf{100.0 / 100.0} \\
\bottomrule
\end{tabular*}\par\vspace{2.5pt}
\begin{minipage}{\textwidth}\scriptsize $^*$S, O, and T denote shorts, opens, and 180\,s timeouts on \textit{Corpus-107}. Shorts and opens can coexist. Other failures include malformed JSON and missing devices. $^{\mathrm{a}}$JSON API (GLM-5.3 and DeepSeek-V4-Flash used non-thinking mode). $^{\mathrm{b}}$Claude Code CLI. $^{\mathrm{c}}$Codex CLI. $^\dagger$Token counts include input, output, and reasoning for nonzero metered responses, excluding the fixed 7,623-token Codex CLI overhead.\end{minipage}
\end{table}

\begin{table}[!htbp]
\caption{How verification changes policy outcomes on 113 circuits}
\label{tab:llm-gate}
\centering
\scriptsize
\setlength{\tabcolsep}{2.2pt}
\renewcommand{\arraystretch}{1.05}
\begin{tabular*}{\textwidth}{@{\extracolsep{\fill}}lccccccc@{}}
\toprule
\textbf{Model / Gate condition} & \textbf{Hard-fail} & \textbf{Harmed$^{*}$} & \textbf{Improved$^{*}$} & \textbf{$\Sigma\Delta$} & \textbf{$\Sigma\Delta$} & \textbf{$\Sigma\Delta$} & \textbf{Assert} \\
 & \textbf{\% (n)} & \textbf{\% (n)} & \textbf{\% (n)} & \textbf{cross.} & \textbf{sym.} & \textbf{bends} & \textbf{lost} \\
\midrule
\multicolumn{8}{@{}l}{\textit{DeepSeek-V4.1-Flash (339 sets = 113 query cells $\times$ 3 runs: one $T\!=\!0$, two $T\!=\!0.7$; stateless JSON API)}} \\[1pt]
Ungated decisions & \nRevArbDsRawHard & \nRevArbDsRawHarm & \nRevArbDsRawImpr & \nRevArbDsRawdCross & \nRevArbDsRawdSym & \nRevArbDsRawdBends & \nRevArbDsRawLost \\
All actions, basic checks & \nRevArbDsSigHard & \nRevArbDsSigHarm & \nRevArbDsSigImpr & \nRevArbDsSigdCross & \nRevArbDsSigdSym & \nRevArbDsSigdBends & \nRevArbDsSigLost \\
\textbf{GUARD four-stage acceptance gate} & \textbf{\nRevArbDsGuardHard} & \textbf{\nRevArbDsGuardHarm} & \textbf{\nRevArbDsGuardImpr} & \textbf{\nRevArbDsGuarddCross} & \textbf{\nRevArbDsGuarddSym} & \textbf{\nRevArbDsGuarddBends} & \textbf{\nRevArbDsGuardLost} \\
\midrule
\multicolumn{8}{@{}l}{\textit{GPT-6.1-Sol (113 query-raising cells, $T\!=\!0$; stateless JSON API)}} \\[1pt]
Ungated decisions & \nRevArbSolRawHard & \nRevArbSolRawHarm & \nRevArbSolRawImpr & \nRevArbSolRawdCross & \nRevArbSolRawdSym & \nRevArbSolRawdBends & \nRevArbSolRawLost \\
Structural choices only, basic checks & 0.0 (0) & \nPrArbSolTieOnlyHarm & \nPrArbSolTieOnlyImprPct{} (\nPrArbSolTieOnlyImpr) & \nPrArbSolTieOnlydCross & \nPrArbSolTieOnlydSym & \nPrArbSolTieOnlydBends & \nPrArbSolTieOnlyLost \\
All actions, basic checks & \nRevArbSolSigHard & \nRevArbSolSigHarm & \nRevArbSolSigImpr & \nRevArbSolSigdCross & \nRevArbSolSigdSym & \nRevArbSolSigdBends & \nRevArbSolSigLost \\
\textbf{GUARD four-stage acceptance gate} & \textbf{\nRevArbSolGuardHard} & \textbf{\nRevArbSolGuardHarm} & \textbf{\nRevArbSolGuardImpr} & \textbf{\nRevArbSolGuarddCross} & \textbf{\nRevArbSolGuarddSym} & \textbf{\nRevArbSolGuarddBends} & \textbf{\nRevArbSolGuardLost} \\
\midrule
\multicolumn{8}{@{}l}{\textit{GPT-6.3-Astra (113 query-raising cells; Codex CLI, median \nPrArbAstraTokMedK{} tok/cell$^{\dagger}$)}} \\[1pt]
Ungated decisions & \nRevArbAstraRawHard & \nRevArbAstraRawHarm & \nRevArbAstraRawImpr & \nRevArbAstraRawdCross & \nRevArbAstraRawdSym & \nRevArbAstraRawdBends & \nRevArbAstraRawLost \\
Structural choices only, basic checks & \nPrArbAstraTieOnlyHard & \nPrArbAstraTieOnlyHarm & \nPrArbAstraTieOnlyImprPct{} (\nPrArbAstraTieOnlyImpr) & \nPrArbAstraTieOnlydCross & \nPrArbAstraTieOnlydSym & \nPrArbAstraTieOnlydBends & \nPrArbAstraTieOnlyLost \\
All actions, basic checks & \nRevArbAstraSigHard & \nRevArbAstraSigHarm & \nRevArbAstraSigImpr & \nRevArbAstraSigdCross & \nRevArbAstraSigdSym & \nRevArbAstraSigdBends & \nRevArbAstraSigLost \\
\textbf{GUARD four-stage acceptance gate} & \textbf{\nRevArbAstraGuardHard} & \textbf{\nRevArbAstraGuardHarm} & \textbf{\nRevArbAstraGuardImpr} & \textbf{\nRevArbAstraGuarddCross} & \textbf{\nRevArbAstraGuarddSym} & \textbf{\nRevArbAstraGuarddBends} & \textbf{\nRevArbAstraGuardLost} \\
\bottomrule
\end{tabular*}\par\vspace{2.5pt}
\begin{minipage}{\textwidth}\scriptsize $^{*}$Changes are relative to $S_0$ under Section~\ref{sec:admission}. Bends and flow decide the outcome only when primary metrics tie. Basic checks cover validity and structural alignment. The full gate also enforces whole-cell quality and hierarchy consistency. $\Sigma\Delta$ sums changes across all pages of cells passing hard checks. Paired exact McNemar test for Astra vs.\ Sol improvements over 113 cells, $p=\nPrArbAstraVsSolP$. $^\dagger$Astra tie queries include the full rule book, while slot edits omit it. Sol and DeepSeek logs lack complete input token counts.\end{minipage}
\end{table}

Table~\ref{tab:llm-gate} gives the outcome of policy decisions under each gate condition for the three models of Section~\ref{sec:gate-results}.

\end{document}